\documentclass[final]{article} 
\usepackage{iclr2027_conference,times}
\usepackage{url}
\usepackage{enumitem}
\usepackage{bbm}
\usepackage{lipsum}
\usepackage{graphicx}
\usepackage{tcolorbox}
\usepackage{soul}
\usepackage{caption}
\usepackage{subcaption}
\usepackage{wrapfig}
\usepackage{lipsum}
\usepackage{enumitem}
\usepackage{multirow}
\usepackage{tikz}
\usetikzlibrary{arrows.meta}
\usepackage{basic_commands}
\usepackage[endLComment=,italicComments=false]{algpseudocodex}
\usepackage{algorithm}
\usepackage{booktabs}
\usepackage{tabularew}
\usepackage{makecell}
\usepackage{amsthm}
\usepackage{subfiles}

\newtheorem{assumption}{Assumption}
\newtheorem{theorem}{Theorem}
\newtheorem{definition}{Definition}
\newtheorem{lemma}{Lemma}
\crefname{assumption}{assumption}{assumptions}
\Crefname{assumption}{Assumption}{Assumptions}
\crefname{definition}{definition}{definitions}
\Crefname{definition}{Definition}{Definitions}
\crefname{lemma}{lemma}{lemmas}
\Crefname{lemma}{Lemma}{Lemmas}

\AddToHook{cmd/ttfamily/after}{\frenchspacing}

\definecolor{myred}{HTML}{F54254}
\definecolor{myorange}{HTML}{FFB135}
\definecolor{mygreen}{HTML}{10BD35}
\definecolor{myblue}{HTML}{BB2282}
\definecolor{mypurple}{HTML}{9A1C6B}
\definecolor{plgray}{HTML}{999999}
\newcolumntype{R}[1]{>{\raggedleft\arraybackslash}p{#1}}
\newcolumntype{L}[1]{>{\raggedright\arraybackslash}p{#1}}
\renewcommand{\tt}[1]{\texttt{#1}}
\renewcommand{\phi}{\varphi}

\newcommand{\blue}{\textcolor{myblue}}
\newcommand{\rebuttal}[1]{#1}
\newcommand{\methodname}{DTS\xspace}
\newcommand{\Methodname}{Disentanglement from Task Sparsity}

\DeclareMathOperator\supp{supp}
\DeclareMathOperator\vsupp{vsupp}
\newcommand{\sparse}{sparse-support\xspace}

\setlist[itemize]{itemsep=1pt, leftmargin=20pt}

\hypersetup{urlcolor=myblue,citecolor=myblue,linkcolor=myblue}

\title{Disentanglement from Nonlinear Task \\ Sparsity}

\author{Kwanyoung Park \quad Kevin Frans \quad Pieter Abbeel  \\
    UC Berkeley \\
}

\iclrfinalcopy 
\begin{document}

\maketitle

\begin{abstract}
In this work, we study representation learning through \emph{sparsity} of the task: each task depends on only small subset of the factors in the representation. Prior work has theoretically shown that such representations can be recovered through sparsity-aware multi-task learning. However, practical realizations have been limited to linear task heads, limiting their scalability. Extending task sparsity to nonlinear predictors is challenging because sparsity is inherently discrete and therefore difficult to optimize with gradient-based methods. To address this challenge, we propose \textbf{\Methodname~(\methodname)}, a general sparsity-aware representation learning framework for recovering disentangled representations from nonlinear multi-task datasets. \methodname formulates task sparsity as a task-conditioned binary masking problem, imposing sparsity only through the masking operation and allowing nonlinear task heads to learn from the masked features. Empirically, we evaluate \methodname on a multi-task dataset generated following the CLEVR protocol~\citep{johnson2017clevr}. We show that \methodname recovers the underlying disentangled factors from nonlinear tasks and the learned representation enables strong OOD generalization through sparse downstream task learning. Finally, our analysis shows that both the masking architecture and the sparsity objective are crucial for learning disentangled representations from nonlinear tasks.
\end{abstract}

\begin{figure}[h!]
    \centering
    \includegraphics[width=1.0\linewidth]{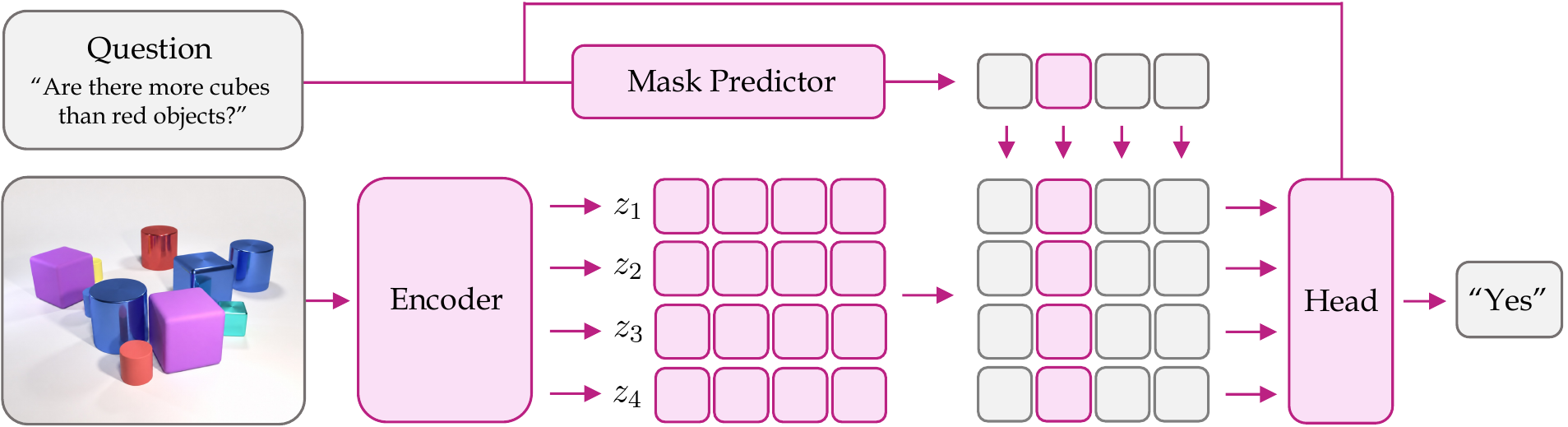}
    \caption{\textbf{Architecture of \methodname}. \methodname formulates the sparsity optimization problem as a task-conditioned binary masking problem. Sparsity is imposed by penalizing the masking probability, which can be optimized with gradient descent.}
    \label{fig:placeholder}
\end{figure}

\section{Introduction}

Occam's razor suggests that, among hypotheses that explain the observed data equally well, we should prefer the simpler one~\citep{domingos1998occam,rissanen1978modeling}.
Among several possible definitions of simplicity~\citep{rissanen1978modeling,vapnik1971uniform,bartlett2002rademacher},
we focus on the \emph{sparsity} of a task in this work:
the solution to the task should depend on the minimal subset of the underlying ground-truth factors~\citep{jalali2010dirty,maurer2013sparse}.
For example, a robotic policy grasping a mug should ignore distractors or lighting conditions, and predicting a pedestrian's path should not depend on its clothing or other minor visual attributes. If the representation disentangles such task-relevant factors from irrelevant ones, a \emph{sparse} predictor that prefers to prune out irrelevant factors can support out-of-distribution (OOD) generalization~\citep{fumero2023leveraging,lachapelle2023synergies,lachapelle2024nonparametric}. 

How can we learn such disentangled representation from data, without access to the ground-truth factors? Prior works has theoretically shown that such representations can be recovered from multi-task learning with sparsity-aware predictors, which try to minimize the number of input factors used for each task~\citep{lachapelle2023synergies,fumero2023leveraging,lachapelle2024nonparametric}.
However, practical realizations of those methodologies were limited to linear task heads, restricting those to tasks that are linearly decodable from the representation, lacking scalability.

The main challenge of optimizing task sparsity for nonlinear predictors stems from the discontinuity of sparsity. Ideally, we would like to minimize the number of latent factors each task depends on, but this objective is discontinuous and thus cannot be optimized with gradient-based methods. While this $\ell_0$ optimization problem can be relaxed with $\ell_1$ regularization for linear predictors~\citep{tibshirani1996regression}, this is no longer true for neural networks~\citep{scardapane2017group,yamada2020feature}. Therefore, extending task sparsity beyond linear predictors requires a fundamentally different approach compared to prior works.


To this end, we propose \textbf{\Methodname~(\methodname)}, a general sparsity-aware representation learning framework that recovers disentangled representation from nonlinear multi-task datasets. 
\methodname optimizes the task sparsity via gradient descent, by formulating the sparsity optimization problem as a task-conditioned binary masking problem.
Specifically, given a task, \methodname predicts a masking probability for each latent dimension and samples a binary mask from the corresponding Bernoulli distribution. 
These probabilities can be minimized via gradient descent for task sparsity, as the sum of the probabilities is exactly the expected $\ell_0$ norm of the sampled mask~\citep{yamada2020feature}. Therefore, by penalizing these probabilities, we can directly minimize the expected number of latent factors available to each task. For learning the task, we can attach any nonlinear task head on top of the masked representation.

Empirically, we evaluate \methodname on a synthetic multi-task dataset consisting of $1$M images and over $3000$ tasks, generated following the CLEVR
protocol~\citep{johnson2017clevr}. We first show that \methodname can recover the underlying disentangled representation from this nonlinear multi-task dataset, while prior disentanglement works cannot. Moreover, we show that this disentangled representation can enable OOD generalization via sparsity. 
Finally, we show that the \methodname's masking architecture and training objectives are crucial for learning disentangled representation from nonlinear tasks.
These empirical evaluations show that \methodname learns disentangled representation from nonlinear multi-task datasets, and enables OOD generalization by utilizing \emph{task sparsity} as an inductive bias.

\section{Related Works}

\textbf{Representation Learning.}
Representation learning aims to learn a representations that capture useful structure from data and facilitate learning of downstream tasks. Early approaches learn representations through autoencoding and reconstruction objectives~\citep{vincent2008extracting,hinton2006reducing}, while more recent methods leverage self-supervised and contrastive objectives to learn from large-scale unlabeled data~\citep{oord2018representation, simclr_chen2020, he2020momentum,grill2020bootstrap,he2022masked}. Multi-task learning provides another approach by jointly training a shared representation across multiple supervised tasks, encouraging the representation to capture factors useful across tasks~\citep{caruana1997multitask,standley2020tasks,zamir2018taskonomy,xin2022current}. 
More recently, large-scale multimodal and vision language models (VLMs) have demonstrated that representations learned from diverse auxiliary supervision can transfer effectively to new tasks~\citep{radford2021learning, radford2019language, jia2021scaling, beyer2024paligemma}. 
Our work shares the goal of learning transferable representations from multi-task learning, but emphasizes that the representation alone is insufficient for OOD generalization (\Cref{sec:impossibility}), without the assumption in the structure of the task and a learning rule that exploits that structure (\Cref{sec:possibility}). We therefore learn a representation that each tasks depends on small subset of the representation, combined with sparsity-aware learning rule for downstream tasks.



\textbf{Disentangled Representations.}
Disentangled representation learning aims to learn representations that distinct latent factors correspond to distinct dimensions or components, separating the underlying sources of variation in the data~\citep{higgins2018towards,locatello2019challenging}. A large body of work has explored disentanglement through generative models~\citep{higgins2017beta,kim2018disentangling,chen2018isolating,chen2016infogan,kumar2017variational,yang2022visual,yang2024diffusion,jun2025disentangling}, weak or supervised signals~\citep{shu2019weakly,locatello2020weakly,khemakhem2020variational}, and inductive biases such as independence and group structure~\citep{moran2021identifiable,zheng2022identifiability,quessard2020learning,klindt2020towards}. However, prior work primarily evaluates disentanglement according to properties of the representation itself, such as statistical independence or alignment with predefined semantic factors. In contrast, we study disentanglement from the perspective of \emph{task sparsity}, where a representation can express diverse family of tasks only using its sparse subsets. This view allows the representation to be identified from multi-task learning and provides a direct connection between representation learning and OOD generalization of unseen tasks.

\textbf{Disentangled Representations from Task Sparsity.}
Task sparsity has long been explored for learning disentangled and transferable representations. In particular, ~\citet{lachapelle2023synergies} shows that when tasks can be predicted by sparse linear map, sufficiently rich task distributions can identify disentangled representations and improve generalization.~\citet{fumero2023leveraging} similarly introduce sparse sufficiency and feature minimality as principles for learning disentangled representations with multi-task learning. Sparsity has also been exploited with causal mechanisms~\citep{lachapelle2022disentanglement, lachapelle2024nonparametric}, tree structures~\citep{layne2024sparsity} to improve OOD generalization. However, existing practical realizations of prior works rely on linear task heads, limiting their scalability to realistic multi-task datasets where solving each task require expressive nonlinear computation. 
Our work extends task sparsity to nonlinear tasks by formulating sparse factor selection as a task-conditioned sparse mask prediction.

\section{Preliminaries}

\textbf{Problem setting (OOD generalization).}
Let $P_X$ denote a distribution over the input space $\mathcal{X}$, and let $P_U$ denote the conditional distribution restricted to a subspace $U \subset \mathcal{X}$, i.e., $\operatorname{supp}(P_U) \subsetneq \operatorname{supp}(P_X)$. We assume access to a large multi-task dataset sampled from $P_X$, where each sample is annotated with labels for a collection of auxiliary tasks. 
In addition, we are given a new downstream task whose supervision is available only for samples drawn from $P_U$. 
Our objective is to learn a representation $\phi:\mathcal{X}\rightarrow\mathcal{Z}$ from the multi-task learning from $P_X$, such that a downstream predictor trained solely on labeled samples from $P_U$ generalizes to the full distribution $P_X$.

This setting differs from conventional learning setup, where the samples from the training set eventually cover the test distribution. Here, even infinitely many labeled samples from $P_U$ cannot reveal the behavior of the task outside $U$. Consequently, OOD generalization requires additional structural assumptions on the task, and requires the representation (and the downstream learning rule) to exploit those structures.

\section{Motivation: Where OOD Generalization is Possible}

In this section, we provide a theoretical motivation for \emph{task sparsity} as an inductive bias for OOD generalization. We first show that OOD generalization is fundamentally impossible with representation learning alone, without structural assumptions on the task family and a learning rule that exploits that structure (\Cref{sec:impossibility}). In contrast, if the downstream tasks have a sparse structure, then having both sparsity-aware learning rule and disentangled representation enables OOD generalization by uniquely identifying the downstream solution (\Cref{sec:possibility}). Finally, we establish that the disentangled representation can be recovered from sufficiently rich auxiliary tasks with sparsity-aware learning rule (\Cref{sec:identifiability}). Throughout, we consider a binary latent space $\mathcal{Z}=\{0,1\}^d$. 

\subsection{OOD generalization is impossible with representation alone}
\label{sec:impossibility}

We begin with the unconstrained setting, where the learning rule makes no structural assumptions about the downstream task. Recall that the downstream task is observed only on a restricted subspace $U\subsetneq X$, while evaluation is performed over the full distribution $X$. Even with infinitely many labeled samples from $U$, there are generally many functions that agree on all observations in $U$ but behave differently outside it. Thus, without additional task structure, the target function is fundamentally unidentifiable.

\begin{theorem}[Impossibility without Task Structure]
\label{thm:impossibility}
Let $\mathcal{F}$ denote the family of all measurable downstream tasks
$f:\mathcal{X}\rightarrow\mathbb{R}$. For any representation
$\phi:\mathcal{X}\rightarrow\mathcal{Z}$, there exists a downstream task
$f\in\mathcal{F}$ and a restricted subspace $U\subsetneq X$ such that
labeled observations of $f$ restricted to $U$ do not uniquely determine
$f$ on $X$.
\end{theorem}

Theorem~\ref{thm:impossibility} shows that no representation can resolve this ambiguity: multiple predictors can perfectly match with all observations on $U$ while making different predictions outside it. In particular, a representation may achieve generalization by discarding factors that are irrelevant to one particular task, but those factors may be essential for other tasks.
This motivates introducing structural assumptions on the downstream task family, along with a learning rule that exploits them. In the next section, we show that task sparsity provides such a structure, and can enable OOD generalization beyond the observed subspace, when sparsity is incorporated into the learning rule.


\subsection{OOD generalization is possible when tasks are sparse}
\label{sec:possibility}

We introduce two assumptions that characterize when OOD generalization is possible. First, we assume that there exists a latent representation in which downstream tasks depend on a small subset of the underlying factors. This assumption reflects the observation that many real-world tasks are sparse; for example, a VQA question typically depends only on a few attributes, and a robotic manipulation task depends only on the objects and physical factors relevant to the task.

\begin{assumption}[Sparse Disentangled Representation]
\label{assumption:sparse}
There exists a latent representation $z^\star = \phi^\star(x)\in
\mathcal{Z}$ such that every task is a sparse function of the latent
variables. Specifically, for every task $t$, there exists a predictor
$f_t$ satisfying
\[
y_t = f_t(z^\star),
\]
where $f_t$ depends on only a sparse subset of the latent dimensions
of $z^\star$. Furthermore, the latent is fully utilized:
\[
p(z^\star=z) > 0, \forall z \in \mathcal{Z}.
\]
\end{assumption}

Assumption~\ref{assumption:sparse} formalizes the desired structure of
the latent representation: each task depends on only a small subset of latent factors. Task sparsity limits the information that a downstream predictor must rely on, while full utilization ensures that each dimension of the latent is essential for the downstream tasks.
Together, these properties allow the representation to support OOD generalization, when the labeled subspace contains sufficient information to identify the downstream task via sparsity.

\begin{assumption}[Sparse Task Minimality (\emph{Occam's Razor})]
\label{assumption:identifiability}
Let $z^\star=\phi^\star(x)$ satisfy Assumption~\ref{assumption:sparse},
and let the downstream task be generated as
\[
y=f(z^\star),
\]
where $f$ is $k$-sparse. The ground-truth task $f$ is the unique
sparsest predictor consistent with the supervision on the labeled
subspace $U$. Specifically, if a predictor $g$ satisfies
\[
g(z^\star)=f(z^\star),
\qquad
\forall x\in U,
\]
then $g$ depends on at least as many latent variables as $f$, with equality only if $g \equiv f$.
\end{assumption}


\Cref{assumption:identifiability} assumes the sparsity version of \emph{Occam's razor}: among hypotheses that explain the observed data, the ground-truth task is the sparsest one. With this assumption, now we show that sparsity-aware learning rule can enable OOD generalization.


\begin{theorem}[OOD generalization under Sparse Representations]
\label{thm:possibility}
Let $z^\star=\phi^\star(x)$ denote the latent representation satisfying
Assumption~\ref{assumption:sparse}. Suppose the downstream task is
generated as
\[
y=f(z^\star),
\]
where $f$ is $k$-sparse and $x$ is sampled from subspace $U$ following Assumption~\ref{assumption:identifiability}.

Then the learning rule that maximizes the sparsity of the predictor from labeled samples in $U$ uniquely recovers $f$ and therefore generalizes to the full dataset $X$.
\end{theorem}

Theorem~\ref{thm:possibility} demonstrates that if the learning rule chooses most simplest solution among all predictors that explains the dataset, then the solution is unique and equals the ground-truth task, therefore generalizes beyond the support of the labeled data. Notably, the learner requires no knowledge of the sparsity level $k$: the sparsity of the task is recovered by the learning rule, not assumed by it (Please refer to \Cref{sec:proof_possibility} for a formal proof). The remaining question is therefore how to recover such a representation. 
 

\subsection{Sparse Representations are uniquely identified by sparse tasks}
\label{sec:identifiability}

\Cref{thm:possibility} assumes access to a latent representation satisfying Assumption~\ref{assumption:sparse}. We now show that such a representation can be identified from a sufficiently rich collection of sparse auxiliary tasks. 

\begin{theorem}[Identifiability from Task Sparsity (Informal)]
\label{thm:population_identifiability}
Let $z^\star=\phi^\star(x)\in\mathcal{Z}$ denote the ground-truth
representation satisfying Assumption~\ref{assumption:sparse}, and suppose
the auxiliary tasks are sampled from a sufficiently rich \sparse task
distribution $\mathcal{D}_{\mathcal T}$. 
Then, every global optimizer $\hat{z}^\star$ of a sparsity-aware multi-task learning rule satisfies
\[
\hat{z}^\star = P\left( h_1(z^\star_1(x)),\ldots,h_d(z^\star_d(x)) \right),
\]
where $P$ is a permutation and each $h_i$ is invertible.
\end{theorem}

Theorem~\ref{thm:population_identifiability} establishes that the representation can be recovered from multi-task learning with sparsity-aware learning rule, up to permutation and element-wise transformations. This theorem provides the theoretical motivation for our learning objective in \Cref{sec:method}, which optimizes the expected task sparsity. 

\textbf{Scope of \Cref{thm:population_identifiability}.}
\rebuttal{We would like to emphasize that the assumptions used to establish \Cref{thm:population_identifiability} are idealized sufficient conditions. For example, consider three fully supported binary factors, a sufficient three-bit learned representation, and tasks uniformly sampled from all pairwise conjunctions, $f_{ij}^{a,b}(z)=\mathbf{1}[z_i=a,\ z_j=b]$ (12 tasks in total).
While these tasks do not have a common anchor, the disentangled representation still uniquely minimizes expected task support. 
Our theorem therefore provides a motivation for the learning principle under explicit assumptions, rather than a complete characterization of when it succeeds. We provide empirical evidence that the proposed principle might remain useful beyond the theorem’s assumptions in} \Cref{sec:experiments}.

\section{\methodname: \Methodname}
\label{sec:method}


Motivated by our theoretical results, we introduce \methodname (\Methodname), a framework for learning disentangled representations in which downstream tasks depend on only a small subset of latent factors, while still allowing expressive \emph{nonlinear} task heads over the selected factors. Our key design choice is to formulate sparsity optimization as a task-conditioned mask prediction problem, replacing the non-differentiable sparsity objective with a differentiable expected sparsity of the sampled mask. We describe the sparsity objective in \Cref{subsec:sparsity}, the mutual information objective for discouraging redundant latent dimensions in \Cref{subsec:MI}, and the joint multi-task training of the encoder and task heads in \Cref{subsec:tasks}.





\subsection{Disentangled Representation Learning with Task Sparsity}
\label{subsec:sparsity}

\textbf{DETR encoder.} Given an input image $x$, we encode the image to a set of tokens $\{z_1,\ldots,z_K\}$ using DETR~\citep{carion2020end} encoder $F_{\theta}$. Specifically, the image is encoded to $K$ tokens, each represented by a $d$-dimensional binary vector:
\begin{align}
z = \{z_1,\ldots,z_K\},
\qquad
z_k\in\{0,1\}^{d}.
\end{align}
Each dimension of token is intended to represent an individual latent property of the corresponding object, such as ``is red,'' ``is small,'' or ``is a sphere,'' if we learn a disentangled representation.

The binary representation is learned jointly with the downstream task objectives. During training, we use a straight-through gradient estimator~\citep{bengio2013estimating} to enable gradient-based optimization through the discrete latent variables. 
Specifically, given encoder probabilities $\{p_k\} =  \sigma(F_{\theta}(x)) \in [0,1]^d$, we compute
\begin{align}
\label{eq:sg}
\hat z_{k} \sim \mathrm{Bernoulli}(p_{k}), \
z_k = \operatorname{sg}(\hat z_k - p_k) + p_k,
\end{align}
where $\operatorname{sg}(\cdot)$ denotes the stop-gradient operator and $\sigma(\cdot)$ denotes the sigmoid function. 

\textbf{Task sparsity via masking.} Different tasks depend on different subsets of the latent factors. We therefore introduce a task-conditioned mask predictor that selects the dimensions relevant to each task. Given a task description represented by a question
$q=[w_1,\ldots,w_L]$, we predict a binary mask $m_q \in \{0, 1\}^d$ that is shared across the tokens. Specifically, a transformer $G_\phi$ predicts gate probability $\pi_q = G_\phi(q)\in [0,1]^{d}$, and we use a straight-through estimator to obtain a binary task mask from the probability:
\begin{align}
\hat m_{q} &\sim \mathrm{Bernoulli}(\pi_{q}), \
m_{q}
=\operatorname{sg}\left(\hat m_{q}-\pi_{q}\right)+\pi_{q}.
\label{eq}
\end{align}
We mask out the dimensions of the tokens with the predicted mask and obtain the task-conditioned tokens $\tilde z_{\cdot \mid q} = \{ \tilde z_{1 \mid q}, \tilde z_{2 \mid q}, \cdots, \tilde z_{K \mid q}\}$ as 
\begin{align}
z_{k|q} = z_k\odot m_q,
\end{align}
where $\odot$ denotes element-wise multiplication. 
Here, the non-zero elements of $m_q$ controls the sparsity of this task. We can directly optimize the expected sparsity $\E_{q \sim D, m_q \sim \mathrm{Bernoulli}(\pi_q)}[\|m_q\|_0]$ by minimizing the probability $\E_{q \sim D}[\pi_q]$~\citep{yamada2020feature}:
\begin{align}
\mathcal{L}_{\mathrm{sp}} = \E_{q \sim D}[\pi_q].
\end{align}

\subsection{Removing the redundancy of Latent Factors}
\label{subsec:MI}
One problem that rises in the practical scenario is that, we do not know the dimension of the ground-truth representation as we did in the theoretical derivation. With slack dimensions for the representation, task sparsity alone does not prevent the representation from containing redundant or derived factors. For example, the model could represent an additional factor as
\begin{align}
z_i = z_j \land z_k,
\end{align}
which may allow some tasks to be represented using fewer dimensions while making the representation redundant. While this is beneficial in terms of the sparsity, this is not desirable for OOD generalization, as it makes the latent unidentifiable from the subspace (e.g., training from $z_j=1$ subspace makes $z_i$ and $z_k$ unidentifiable, it might use $z_i$ instead of the true variable $z_k$, and fail to generalize on the full dataset). We therefore additionally encourage each latent dimension to contain information that cannot be predicted from the other dimensions.

For each token $z_k$, we measure the dependence between a latent dimension $z_{k,i}$ and another latent dimension $z_{k,j}$ using their mutual information:
\begin{align}
I(z_{k,i};z_{k,j})
=
\sum_{a,b\in\{0,1\}}
p_{ij}(a,b)
\log
\frac{p_{ij}(a,b)}
{p_i(a)p_j(b)}.
\end{align}
Since the latent variables are binary, the joint distribution contains only four outcomes and the mutual information can therefore be computed in closed form. Thus, rather than introducing an additional neural network to estimate these quantities, we compute the probabilities directly from the minibatch. Given a batch of $B$ examples, the empirical distribution can be calculated as 
\begin{align}
p_i(a) = \frac{1}{B}
\sum_{n=1}^{B}p_{k,i}^{(n)}\cdot a + (1-p_{k,i}^{(n)}) (1-a),
\end{align}
where \rebuttal{$l_{k,i}$ is the logit from the network} and $p_{k,i} = \sigma(l_{k,i})$. We denote the mutual information calculated by the minibatch statistics as $\hat I(z_{k,i};z_{k,j})$. 
We minimize the aggregated pairwise mutual information,
\begin{align}
\label{eq:ind}
\mathcal{L}_{\mathrm{MI}}
=
\sum_{k=1}^{K}
\sum_{i<j}
\hat I(z_{k,i};z_{k,j}).
\end{align}
This objective encourages latent dimensions within each token to be statistically independent, discouraging redundant representations in which one property can be inferred from another. 

\subsection{Task objectives}
\label{subsec:tasks}
\methodname utilizes a general transformer head, so \methodname can learn a disentangled representation from any nonlinear tasks. Akin to the VLM architectures, the inputs to the VQA prediction head are concatenation of visual tokens and language tokens 
\begin{align}
[\tilde{z}, q] = \tilde z_1,\ldots,\tilde z_K,
w_1,\cdots,w_L,
\end{align}
and it learns from a task objective from the multi-task dataset $\mathcal{D}$:
\begin{align}
  \mathcal{L}_{\mathrm{VQA}} = \E_{(x,q,y) \sim \mathcal{D}}\left[ -\log p_{\psi}(y ~| ~\tilde{z},q)\right].  
\end{align}
We do not apply positional encoding on the visual latents and apply only at the language token embedding, as the tokens have a set structure. 


We additionally include an image reconstruction objective to encourage the learned tokens to preserve sufficient information about the input. Since reconstruction is not expected to depend on only a sparse subset of latent factors, we do not apply the task-conditioned mask to this objective. Instead, we pass the feature vectors from the layer immediately preceding token sampling ( denoted as $h(x)$) to the decoder $p_{\omega}$ to reconstruct the input image: 
\begin{align}
\mathcal{L}_{\mathrm{rec}} = \E_{x \sim \mathcal{D}}\left[\|p_{\omega}(h(x)) - x\|^2_2\right].
\end{align}

The representation encoder, task-conditioned gate, and VQA prediction head are trained jointly. Given an input image $x$ and question $q$, 
The overall training objective is
\begin{align}
\mathcal{L}
=
\mathcal{L}_{\mathrm{VQA}}
+
\lambda_{\mathrm{rec}} \mathcal{L}_{\mathrm{rec}}
+
\lambda_{\mathrm{sp}}\mathcal{L}_{\mathrm{sp}}
+
\lambda_{\mathrm{MI}}\mathcal{L}_{\mathrm{MI}}.
\end{align}
The VQA objective ensures that the learned representation retains sufficient information to solve the auxiliary tasks, while the sparsity and independence objectives impose the structural bias required for disentanglement and OOD generalization.


\section{Experiments}
\label{sec:experiments}

We now empirically show that \methodname can learn disentangled representations from nonlinear multi-task datasets, enabling OOD generalization. 
First, we show that \methodname is able to recover disentangled representations from nonlinear multi-task datasets, while prior disentanglement works 
fail to learn the representation (\Cref{subsec:exp_bitmatch}). Second, we show that this disentangled representation enables OOD generalization with sparsity-aware learning rule (\Cref{subsec:exp_ood}). 
Finally, we analyze each components of \methodname and show that its training objectives and masking architecture is crucial for achieving OOD generalization (\Cref{subsec:exp_analysis}). Results are aggregated over 4 seeds, and we report its mean and standard deviation. 







\textbf{Baselines.}
We compare \methodname against disentangled representation learning methods, including $\beta$-VAE~\citep{higgins2017beta}, TC-VAE~\citep{chen2018isolating}. We also compare with PACS~\citep{fumero2023leveraging}, a prior task-sparsity approach that utilized linear heads. We also compare with conventional transformers (denoted as vanilla), without masking algorithm nor binary latents.

\begin{table}[t!]
\captionsetup{labelfont=footnotesize}
\caption{
\footnotesize
\textbf{\methodname shows better disentanglement.} 
We report the average of TPR (true positive rate) and TNR (true negative rate), 50\% being the floor accuracy can be achieved by chance. The matching accuracy is averaged over the validation set. \methodname successfully recovers a disentangled representation ($98\%$ in average), while prior approaches cannot (best baseline having $78\%$ in average).
Best scores are highlighted in \color{myblue}{magenta}.
}
\label{table:state_recovery}

\vspace{-0.5em}
\centering
\scalebox{0.8}
{

\begin{tabular*}{1.17\textwidth}{p{2.3cm} R{0.6cm}@{\hspace{0.05cm}}L{0.6cm} 
R{0.6cm}@{\hspace{0.05cm}}L{0.6cm} 
R{0.6cm}@{\hspace{0.05cm}}L{0.6cm} 
R{0.6cm}@{\hspace{0.05cm}}L{0.6cm} 
R{0.6cm}@{\hspace{0.05cm}}L{0.6cm} 
R{0.6cm}@{\hspace{0.05cm}}L{0.6cm} 
R{0.8cm}@{\hspace{0.05cm}}L{0.6cm} |
R{0.6cm}@{\hspace{0.05cm}}L{0.6cm} 
}
\toprule
\multicolumn{1}{l}{\tt{Algorithm}} & \multicolumn{2}{c}{\makebox[1.15cm]{\tt{Color}}} & \multicolumn{2}{c}{\makebox[1.15cm]{\tt{Shape}}} & \multicolumn{2}{c}{\makebox[1.15cm]{\tt{Size}}} & \multicolumn{2}{c}{\makebox[1.15cm]{\tt{Material}}} & \multicolumn{2}{c}{\makebox[1.15cm]{\tt{PosX}}} & \multicolumn{2}{c}{\makebox[1.15cm]{\tt{PosY}}} & \multicolumn{2}{c}{\makebox[1.75cm]{\tt{Presence}}} & \multicolumn{2}{|c}{\makebox[1.15cm]{\tt{Avg.}}}\\
\midrule
\tt{Vanilla} & \tt{73} & {\tiny $\pm$\tt{2}} & \tt{84} & {\tiny $\pm$\tt{4}} & \tt{81} & {\tiny $\pm$\tt{3}} & \tt{82} & {\tiny $\pm$\tt{3}} & \tt{79} & {\tiny $\pm$\tt{3}} & \tt{77} & {\tiny $\pm$\tt{1}} & \tt{82} & {\tiny $\pm$\tt{1}} & \tt{78} & {\tiny $\pm$\tt{0}} \\
\tt{$\beta$-VAE} & \tt{75} & {\tiny $\pm$\tt{2}} & \tt{86} & {\tiny $\pm$\tt{3}} & \tt{85} & {\tiny $\pm$\tt{3}} & \tt{84} & {\tiny $\pm$\tt{2}} & \tt{76} & {\tiny $\pm$\tt{2}} & \tt{75} & {\tiny $\pm$\tt{2}} & \tt{82} & {\tiny $\pm$\tt{2}} & \tt{78} & {\tiny $\pm$\tt{1}} \\
\tt{TC-VAE} & \tt{80} & {\tiny $\pm$\tt{5}} & \tt{80} & {\tiny $\pm$\tt{11}} & \tt{88} & {\tiny $\pm$\tt{7}} & \tt{83} & {\tiny $\pm$\tt{4}} & \tt{62} & {\tiny $\pm$\tt{6}} & \tt{64} & {\tiny $\pm$\tt{8}} & \tt{76} & {\tiny $\pm$\tt{3}} & \tt{72} & {\tiny $\pm$\tt{5}} \\
\tt{PACS} & \tt{58} & {\tiny $\pm$\tt{4}} & \tt{67} & {\tiny $\pm$\tt{5}} & \tt{81} & {\tiny $\pm$\tt{2}} & \tt{81} & {\tiny $\pm$\tt{2}} & \tt{56} & {\tiny $\pm$\tt{2}} & \tt{57} & {\tiny $\pm$\tt{3}} & \tt{69} & {\tiny $\pm$\tt{6}} & \tt{61} & {\tiny $\pm$\tt{1}} \\
\midrule
\tt{\color{myblue}{\methodname}} & \tt{\color{myblue}{100}} & {\tiny $\pm$\tt{0}} & \tt{\color{myblue}{96}} & {\tiny $\pm$\tt{6}} & \tt{\color{myblue}{100}} & {\tiny $\pm$\tt{0}} & \tt{\color{myblue}{100}} & {\tiny $\pm$\tt{0}} & \tt{\color{myblue}{97}} & {\tiny $\pm$\tt{1}} & \tt{\color{myblue}{97}} & {\tiny $\pm$\tt{1}} & \tt{\color{myblue}{94}} & {\tiny $\pm$\tt{2}} & \tt{\color{myblue}{98}} & {\tiny $\pm$\tt{1}} \\

\bottomrule
\end{tabular*}
}
\vspace{-1.0em}
\end{table}

\subsection{Disentanglement from Nonlinear Multi-task Datasets}
\label{subsec:exp_bitmatch}
We first examine whether \methodname is able to recover disentangled representations from the nonlinear multi-task datasets. 

\textbf{Tasks and datasets.}
We expand the CLEVR dataset~\citep{johnson2017clevr} from 70K to 1M images using the official CLEVR dataset's generation and rendering code. Each image has a resolution of $192 \times 128$ and contains between $3$ and $10$ objects. Each object is described by the following properties (with the number of possible values in parentheses): shape (3), color (8), posX (8), posY (8), size (2), material (2), and presence (1), together forming a 32-dimensional binary representation. From these properties, we generate over $3000$ VQA tasks using the question generation templates from CLEVR (see \Cref{tab:task_families} for detailed descriptions of the task families). We note that these VQA templates naturally exhibit task sparsity (e.g., the question ``Are there an equal number of large things and spheres?'' depends only on object's size and shape, but not on its color, position, material).

\textbf{Results.}
Table~\ref{table:state_recovery} reports the matching accuracy between the ground-truth factors and the learned latent dimension that matches that factor the best. Because the binary labels are imbalanced, we define matching accuracy as the average of the true positive rate (TPR) and true negative rate (TNR). The results show that \methodname successfully recovers a disentangled representation, achieving $98\%$ matching accuracy across all property categories. In contrast, prior approaches fail to recover the underlying factors, with even the strongest baselines achieving only $78\%$ matching accuracy.

\begin{table}[t!]
\captionsetup{labelfont=footnotesize}
\caption{
\footnotesize
\textbf{\methodname shows better OOD generalization.} We report the train, validation, test accuracy, and the number of latent dimensions used for solving the tasks of each methods. Training and validation set is sampled from the subspace $U$, while the test set is sampled from the full dataset $X$. The accuracy is averaged over all $72$ tasks. Best scores in test set and sparsity $|S|$ for each task are highlighted in \color{myblue}{magenta}.
}
\label{table:downstream}

\vspace{-0.5em}
\centering
\scalebox{0.89}
{

\begin{tabular*}{0.74\textwidth}{p{3.0cm} R{0.6cm}@{\hspace{0.05cm}}L{0.6cm}
R{0.6cm}@{\hspace{0.05cm}}L{0.6cm}
R{0.6cm}@{\hspace{0.05cm}}L{0.6cm}
R{0.8cm}@{\hspace{0.05cm}}L{0.8cm}
}
\toprule
\multicolumn{1}{l}{\tt{Algorithm}} & \multicolumn{2}{c}{\makebox[1.15cm]{\tt{Train}}} & \multicolumn{2}{c}{\makebox[1.15cm]{\tt{Val}}} & \multicolumn{2}{c}{\makebox[1.15cm]{\tt{Test}}} & \multicolumn{2}{c}{\makebox[1.15cm]{\tt{$|S|$}}} \\
\midrule
\tt{Vanilla} & \tt{100} & {\tiny $\pm$\tt{0}} & \tt{98} & {\tiny $\pm$\tt{0}} & \tt{89} & {\tiny $\pm$\tt{1}} & \tt{736} & {\tiny $\pm$\tt{109}} \\
\tt{$\beta$-VAE} & \tt{100} & {\tiny $\pm$\tt{0}} & \tt{97} & {\tiny $\pm$\tt{1}} & \tt{86} & {\tiny $\pm$\tt{4}} & \tt{1276} & {\tiny $\pm$\tt{584}} \\
\tt{TC-VAE} & \tt{100} & {\tiny $\pm$\tt{0}} & \tt{95} & {\tiny $\pm$\tt{1}} & \tt{76} & {\tiny $\pm$\tt{7}} & \tt{1627} & {\tiny $\pm$\tt{669}} \\
\tt{PACS} & \tt{89} & {\tiny $\pm$\tt{5}} & \tt{80} & {\tiny $\pm$\tt{1}} & \tt{76} & {\tiny $\pm$\tt{1}} & \tt{159} & {\tiny $\pm$\tt{117}} \\
\midrule
\tt{\color{myblue}{\methodname}} & \tt{100} & {\tiny $\pm$\tt{0}} & \tt{97} & {\tiny $\pm$\tt{0}} & \tt{\color{myblue}{93}} & {\tiny $\pm$\tt{2}} & \tt{\color{myblue}{7}} & {\tiny $\pm$\tt{1}} \\
\bottomrule
\end{tabular*}
}
\vspace{-1.0em}
\end{table}

\subsection{Generalization for downstream tasks}
\label{subsec:exp_ood}

We now show that the learned disentangled representation transfers to OOD generalization, combined with sparsity-aware learning rule. Specifically, we train the task head on correlated datasets (e.g., all cubes are red, the object in the right is always a cube) and show its generalization to a full distribution. 

\textbf{Tasks and datasets.} 
To evaluate OOD generalization, we generate $15$ biased downstream datasets in which different properties are correlated. Each dataset consists of $10$k images and have $4$ to $5$ downstream tasks per dataset, having $70$ tasks in total. Please refer to \Cref{tab:task_families} for detailed descriptions of the downstream tasks. For these experiments, we do not provide the language instruction to the network. Instead, we treat each task instance as a separate downstream task and train a separate task head for each instance. 

However, we found that optimizing the sparse downstream gate in the single-task setting is sensitive to local optima. To address this issue, we run the optimization with $128$ different initializations and select the solution based on its validation accuracy and sparsity. Except for PACS, which uses an optimization procedure specifically designed for linear heads, we apply this same downstream optimization procedure to all methods, including the ablations. Hence, these comparisons isolate the quality of the learned representations rather than differences in downstream optimization. Please refer to \Cref{subsec:downstream_algo} for details.



\textbf{Results.}
\Cref{table:downstream} reports the training, validation, and test accuracies, with the number of latent dimensions used by each task head. The training and validation sets are sampled from the biased subspace $U$, whereas the test set is sampled from the full data distribution $X$. As shown in Table~\ref{table:downstream}, \methodname is the only method that achieves strong OOD generalization, with $4\%$ gap between validation and test accuracy, while the other methods exhibit larger gaps (except PACS, which severely underfits due to the limited capacity of its linear task head). Importantly, these failures are not due to overfitting (validation accuracies remain close to the training accuracy); the performance gap arises from the distributional shift from the correlated dataset to the full dataset.


\subsection{Analysis}
\label{subsec:exp_analysis}
In this section, we analyze the components in \methodname on enabling disentanglement from nonlinear multi-task dataset. First, we show that \methodname's objective is crucial for OOD generalization. Moreover, we show that \methodname is able to achieve OOD generalization in nonlinear downstream tasks, while prior works with linear task head (e.g., PACS) is not. We reuse the training scheme of previous experiments for representation learning and downstream task evaluation.

\ul{\textbf{Q: How do each component of \methodname's objective matter for OOD generalization?}}

\begin{wraptable}[7]{R}{0.52\textwidth}
\vspace{-1.0em}
\captionsetup{labelfont=footnotesize}
\caption{
\footnotesize
\textbf{Ablation of the training objectives in \methodname.} 
}
\label{table:ablation}

\vspace{-0.5em}
\centering
\scalebox{0.72}
{

\begin{tabular*}{0.72\textwidth}{p{3.4cm} R{0.5cm}@{\hspace{0.05cm}}L{0.5cm}
R{0.5cm}@{\hspace{0.05cm}}L{0.5cm}
R{0.5cm}@{\hspace{0.05cm}}L{0.5cm}
R{0.8cm}@{\hspace{0.05cm}}L{0.8cm}
}
\toprule
\multicolumn{1}{l}{\tt{Algorithm}} & \multicolumn{2}{c}{\makebox[1.05cm]{\tt{Train}}} & \multicolumn{2}{c}{\makebox[1.05cm]{\tt{Val}}} & \multicolumn{2}{c}{\makebox[1.05cm]{\tt{Test}}} & \multicolumn{2}{c}{\makebox[1.05cm]{\tt{$|S|$}}} \\
\midrule
\tt{w/o MI} & \tt{100} & {\tiny $\pm$\tt{0}} & \tt{97} & {\tiny $\pm$\tt{1}} & \tt{91} & {\tiny $\pm$\tt{3}} & \tt{44} & {\tiny $\pm$\tt{24}} \\
\tt{w/o sparsity} & \tt{100} & {\tiny $\pm$\tt{0}} & \tt{98} & {\tiny $\pm$\tt{0}} & \tt{88} & {\tiny $\pm$\tt{1}} & \tt{944} & {\tiny $\pm$\tt{226}} \\
\tt{w/o MI \& sparsity} & \tt{100} & {\tiny $\pm$\tt{0}} & \tt{96} & {\tiny $\pm$\tt{3}} & \tt{83} & {\tiny $\pm$\tt{6}} & \tt{2028} & {\tiny $\pm$\tt{559}} \\
\midrule
\tt{\color{myblue}{\methodname}} & \tt{100} & {\tiny $\pm$\tt{0}} & \tt{97} & {\tiny $\pm$\tt{0}} & \tt{\color{myblue}{93}} & {\tiny $\pm$\tt{2}} & \tt{\color{myblue}{7}} & {\tiny $\pm$\tt{1}} \\
\bottomrule
\end{tabular*}
}
\end{wraptable}

\textbf{A:}
\Cref{table:ablation} reports the training, validation, and test accuracies, together with the number of latent dimensions used by each task head. Removing either the MI objective or the sparsity objective from \methodname \rebuttal{hinders} the test accuracy. These results show that both objectives are important for learning a disentangled representation and achieving OOD generalization.

\ul{\textbf{Q: Does \methodname{} improve nonlinear task generalization over prior sparsity-aware methods?}}

\begin{wraptable}[10]{R}{0.4\textwidth}
\vspace{-1.35em}
\captionsetup{labelfont=footnotesize}
\caption{
\footnotesize
\textbf{\methodname strikes in nonlinear tasks.} 
}
\label{table:linear}

\vspace{-0.5em}
\centering
\scalebox{0.72}
{

\begin{tabular*}{0.51\textwidth}{p{4cm} R{0.5cm}@{\hspace{0.05cm}}L{0.5cm}
R{0.5cm}@{\hspace{0.05cm}}L{0.5cm}
}
\toprule
\tt{Task} & \multicolumn{2}{c}{\tt{PACS}} & \multicolumn{2}{c}{\color{myblue}{\tt{\methodname}}} \\
\midrule
\tt{Linear tasks} \\
\midrule
\tt{Antecedent count} & \tt{\color{myblue}{96}} & {\tiny $\pm$\tt{2}} & \tt{88} & {\tiny $\pm$\tt{6}} \\
\tt{Consequent count} & \tt{\color{myblue}{99}} & {\tiny $\pm$\tt{0}} & \tt{97} & {\tiny $\pm$\tt{2}} \\
\midrule
\tt{Nonlinear tasks} \\
\midrule
\tt{Conjunction} & \tt{65} & {\tiny $\pm$\tt{2}} & \tt{\color{myblue}{95}} & {\tiny $\pm$\tt{4}} \\
\tt{Negated conjunction} & \tt{71} & {\tiny $\pm$\tt{2}} & \tt{\color{myblue}{97}} & {\tiny $\pm$\tt{2}} \\
\tt{Spatial relation} & \tt{54} & {\tiny $\pm$\tt{1}} & \tt{\color{myblue}{87}} & {\tiny $\pm$\tt{3}} \\
\bottomrule
\end{tabular*}
}
\end{wraptable}

\textbf{A:}
To answer this question, we compare our method to PACS, which learns a linear task head, in downstream OOD generalization experiments. \Cref{table:linear} reports test accuracy for each task category. PACS perform better on linear tasks, with achieving higher mean
accuracies. On nonlinear tasks, however, \methodname{} substantially outperforms PACS, achieving $93\%$ vs.\ $63\%$ on average. These improvements shows that nonlinear task head of \methodname is crucial for achieving OOD generalization in nonlinear tasks.

\ul{\textbf{Q: Do we need sparsity-aware learning rule in downstream tasks for OOD generalization?}}

\begin{wraptable}[8]{R}{0.5\textwidth}
\vspace{-1.0em}
\captionsetup{labelfont=footnotesize}
\caption{
\footnotesize
\textbf{\methodname requires sparsity-aware learning rule.}
}
\label{table:learningrule_ablation}

\vspace{-0.5em}
\centering
\scalebox{0.72}
{

\begin{tabular*}{0.66\textwidth}{p{2.8cm}
R{1.2cm}@{\hspace{0.05cm}}L{0.8cm}
R{1.2cm}@{\hspace{0.05cm}}L{0.8cm}
}
\toprule
\multicolumn{1}{l}{\tt{Algorithm}} & \multicolumn{2}{c}{\makebox[2.7cm]{\tt{No sparsity rule}}} & \multicolumn{2}{c}{\makebox[2.5cm]{\tt{Sparsity rule}}} \\
\midrule
\tt{Vanilla} & \tt{\color{myblue}{90}} & {\tiny $\pm$\tt{2}} & \tt{89} & {\tiny $\pm$\tt{1}} \\
\tt{$\beta$-VAE} & \tt{86} & {\tiny $\pm$\tt{4}} & \tt{86} & {\tiny $\pm$\tt{4}} \\
\tt{TC-VAE} & \tt{75} & {\tiny $\pm$\tt{5}} & \tt{76} & {\tiny $\pm$\tt{7}} \\
\tt{PACS} & \tt{76} & {\tiny $\pm$\tt{1}} & \tt{76} & {\tiny $\pm$\tt{1}} \\
\midrule
\tt{\color{myblue}{\methodname}} & \tt{83} & {\tiny $\pm$\tt{2}} & \tt{\color{myblue}{93}} & {\tiny $\pm$\tt{2}} \\
\bottomrule
\end{tabular*}
}
\end{wraptable}

\textbf{A:}
\Cref{sec:impossibility} shows that learning the representation alone is impossible to achieve OOD generalization, and \Cref{sec:possibility} shows that we need a sparsity-aware learning rule for OOD generalization. 
We empirically confirm this result by evaluating \methodname and baselines with and without sparsity penalties during downstream training.
\Cref{table:learningrule_ablation} reports the test accuracy under both learning rules, comparing naive learning rule and sparsity-aware learning rule. 
The performance of \methodname deteriorates without sparsity penalties, whereas it outperforms the baselines when paired with sparsity-aware downstream learning.
These results show that learning a disentangled representation alone is insufficient to ensure OOD generalization in our setting, highlighting the importance of sparsity-aware downstream learning rule for OOD generalization from disentangled representation.

\rebuttal{
\ul{\textbf{Q: Does DTS work in less controlled setting?}}
}

\begin{wraptable}[6]{R}{0.4\textwidth}
\vspace{-1.0em}
\captionsetup{labelfont=footnotesize}
\caption{
\footnotesize
\textbf{\methodname works in CoGenT.}
}
\label{table:cogent}

\vspace{-0.5em}
\centering
\scalebox{0.72}
{

\begin{tabular*}{0.5\textwidth}{p{2.8cm}
R{1.2cm}@{\hspace{0.05cm}}L{0.8cm}
}
\toprule
\multicolumn{1}{l}{\tt{Algorithm}} & \multicolumn{2}{c}{\makebox[2.7cm]{\tt{Matching Accuracy}}} \\
\midrule
\tt{Vanilla} & \tt{89} & {\tiny $\pm$\tt{2}}  \\
\tt{$\beta$-VAE} & \tt{92} & {\tiny $\pm$\tt{2}} \\
\midrule
\tt{\color{myblue}{\methodname}} & \tt{\color{myblue}{98}} & {\tiny $\pm$\tt{1}} \\
\bottomrule
\end{tabular*}
}

\end{wraptable}

\rebuttal{
\textbf{A:}
To evaluate DTS beyond our curated task bank, we conducted an additional experiment using 16K questions from the official CLEVR-CoGenT trainA split, rather than tasks selected under our custom sparsity restriction (we use the same image data, only change the question). These programs have much less controlled sparsity: a median of 5 attribute literals per question, and the sparse relations are biased (50\% involve spatial relations, 85\% involve both shape and color). Then we tested the model in CLEVR-CoGenT valB split. We run DTS, Vanilla and $\beta$-VAE for this experiment. DTS achieves substantially higher matching accuracy compared to the dense continuous and $\beta$-VAE baseline. While this experiment still uses synthetic data and tasks, these results show additional evidence that DTS’s disentanglement extends beyond the restricted original task bank.  
}

\section{Closing remarks}

In this work, we introduced \methodname, a
sparsity-aware representation learning framework that discovers disentangled representations from nonlinear multi-task datasets. We first theoretically show that task sparsity can unlock OOD generalization, and we can learn a corresponding disentangled representation with multi-task learning. We realize this theoretical intuition in \methodname, which formulates task sparsity as task-conditioned binary masking problem and trains a transformer task head that can be used for any nonlinear tasks. We empirically demonstrate that \methodname is able to learn those representation from nonlinear multi-task dataset, and utilize the representation to generalize from correlated datasets. Our analysis shows that the architecture and the objective of \methodname is crucial for learning disentangled representation from nonlinear multi-task dataset.

Several open questions remain for \methodname, suggesting directions for future work. First, the evaluation of \methodname is limited to synthetic VQA tasks with small transformers. Scaling up \methodname to to more diverse, real-world multi-task datasets and larger models could be a promising direction. 
Second, \methodname utilizes pairwise mutual information to encourage independence among latent coordinates, but those pairwise independence does not imply joint independence. Incorporating objectives that capture higher-order dependencies, such as total correlation regularization in TC-VAE~\citep{chen2018isolating}, could be a natural extension.
Finally, sparse downstream adaptation currently requires a multi-start optimization (\Cref{subsec:downstream_algo}) procedure because single-task gate optimization is sensitive to local optima, which is more expensive than a single downstream training run. Developing a more robust and efficient sparse downstream optimizer is therefore an important direction for future work.

\subsection*{AI use statement}

In this work, we used generative AI tools for polishing the writing, formulating mathematical claims, and implementing the methods. We have not used generative AI tools for designing or providing feedback on research methodology or experiments, proposing or refining hypotheses, assisting with translation. Supporting qualitative and thematic data analysis and interpreting the results, and generating synthetic data sets, helping develop theoretical models or conceptual frameworks, providing critical ingredients for proving mathematical claims, assisting in the writing of proofs, cleaning and reformatting dataset, interpreting results, are not applicable to this work. The authors have manually reviewed the paper to prevent plagiarism, and read the LLM-generated code and verified and tested its correctness. We take responsibility for the final content of this work, including text, claims or artifacts produced with the aid of generative AI.

\subsection*{Reproducibility statement} 

We include implementation details needed for reproduction, such as hyperparameters (including the baselines), datasets, and evaluation protocols in \Cref{sec:exp_details}. We provide the full results of each tasks in \Cref{sec:number_results} for better future reproducibility. Clear explanation and the proof of the theoretical results are provided in \Cref{sec:proof}.

\subsection*{Acknowledgments}
Kwanyoung Park is partly supported by the Korea Foundation for Advanced Studies (KFAS). This research was conducted using a computing cluster supported by Lambda. This research was partly supported by Komatsu. Pieter Abbeel holds concurrent appointments as a Professor at UC Berkeley and as an Amazon Scholar. This paper describes work performed at UC Berkeley and is not associated with Amazon. This work was supported in part by an National Science Foundation Fellowship for Kevin Frans, under grant No. DGE 2146752. Any opinions, findings, and conclusions or recommendations expressed in this material are those of the author(s) and do not necessarily reflect the views of the NSF.



\bibliography{iclr2027_conference}

\begin{thebibliography}{55}
\providecommand{\natexlab}[1]{#1}
\providecommand{\url}[1]{\texttt{#1}}
\expandafter\ifx\csname urlstyle\endcsname\relax
  \providecommand{\doi}[1]{doi: #1}\else
  \providecommand{\doi}{doi: \begingroup \urlstyle{rm}\Url}\fi

\bibitem[Bartlett \& Mendelson(2002)Bartlett and Mendelson]{bartlett2002rademacher}
Peter~L Bartlett and Shahar Mendelson.
\newblock Rademacher and gaussian complexities: Risk bounds and structural results.
\newblock \emph{Journal of machine learning research}, 3\penalty0 (Nov):\penalty0 463--482, 2002.

\bibitem[Bengio et~al.(2013)Bengio, L{\'e}onard, and Courville]{bengio2013estimating}
Yoshua Bengio, Nicholas L{\'e}onard, and Aaron Courville.
\newblock Estimating or propagating gradients through stochastic neurons for conditional computation.
\newblock \emph{arXiv preprint arXiv:1308.3432}, 2013.

\bibitem[Beyer et~al.(2024)Beyer, Steiner, Pinto, Kolesnikov, Wang, Salz, Neumann, Alabdulmohsin, Tschannen, Bugliarello, et~al.]{beyer2024paligemma}
Lucas Beyer, Andreas Steiner, Andr{\'e}~Susano Pinto, Alexander Kolesnikov, Xiao Wang, Daniel Salz, Maxim Neumann, Ibrahim Alabdulmohsin, Michael Tschannen, Emanuele Bugliarello, et~al.
\newblock Paligemma: A versatile 3b vlm for transfer.
\newblock \emph{arXiv preprint arXiv:2407.07726}, 2024.

\bibitem[Carion et~al.(2020)Carion, Massa, Synnaeve, Usunier, Kirillov, and Zagoruyko]{carion2020end}
Nicolas Carion, Francisco Massa, Gabriel Synnaeve, Nicolas Usunier, Alexander Kirillov, and Sergey Zagoruyko.
\newblock End-to-end object detection with transformers.
\newblock In \emph{European conference on computer vision}, pp.\  213--229. Springer, 2020.

\bibitem[Caruana(1997)]{caruana1997multitask}
Rich Caruana.
\newblock Multitask learning.
\newblock \emph{Machine learning}, 28\penalty0 (1):\penalty0 41--75, 1997.

\bibitem[Chen et~al.(2018)Chen, Li, Grosse, and Duvenaud]{chen2018isolating}
Ricky~TQ Chen, Xuechen Li, Roger~B Grosse, and David~K Duvenaud.
\newblock Isolating sources of disentanglement in variational autoencoders.
\newblock \emph{Advances in neural information processing systems}, 31, 2018.

\bibitem[Chen et~al.(2020)Chen, Kornblith, Norouzi, and Hinton]{simclr_chen2020}
Ting Chen, Simon Kornblith, Mohammad Norouzi, and Geoffrey~E. Hinton.
\newblock A simple framework for contrastive learning of visual representations.
\newblock In \emph{International Conference on Machine Learning (ICML)}, 2020.

\bibitem[Chen et~al.(2016)Chen, Duan, Houthooft, Schulman, Sutskever, and Abbeel]{chen2016infogan}
Xi~Chen, Yan Duan, Rein Houthooft, John Schulman, Ilya Sutskever, and Pieter Abbeel.
\newblock Infogan: Interpretable representation learning by information maximizing generative adversarial nets.
\newblock \emph{Advances in neural information processing systems}, 29, 2016.

\bibitem[Domingos(1998)]{domingos1998occam}
Pedro Domingos.
\newblock Occam's two razors: The sharp and the blunt.
\newblock In \emph{KDD}, pp.\  37--43, 1998.

\bibitem[Fedus et~al.(2022)Fedus, Zoph, and Shazeer]{fedus2022switch}
William Fedus, Barret Zoph, and Noam Shazeer.
\newblock Switch transformers: Scaling to trillion parameter models with simple and efficient sparsity.
\newblock \emph{Journal of Machine Learning Research}, 23\penalty0 (120):\penalty0 1--39, 2022.

\bibitem[Fumero et~al.(2023)Fumero, Wenzel, Zancato, Achille, Rodol{\`a}, Soatto, Sch{\"o}lkopf, and Locatello]{fumero2023leveraging}
Marco Fumero, Florian Wenzel, Luca Zancato, Alessandro Achille, Emanuele Rodol{\`a}, Stefano Soatto, Bernhard Sch{\"o}lkopf, and Francesco Locatello.
\newblock Leveraging sparse and shared feature activations for disentangled representation learning.
\newblock \emph{Advances in Neural Information Processing Systems}, 36:\penalty0 27682--27698, 2023.

\bibitem[Grill et~al.(2020)Grill, Strub, Altch{\'e}, Tallec, Richemond, Buchatskaya, Doersch, Avila~Pires, Guo, Gheshlaghi~Azar, et~al.]{grill2020bootstrap}
Jean-Bastien Grill, Florian Strub, Florent Altch{\'e}, Corentin Tallec, Pierre Richemond, Elena Buchatskaya, Carl Doersch, Bernardo Avila~Pires, Zhaohan Guo, Mohammad Gheshlaghi~Azar, et~al.
\newblock Bootstrap your own latent-a new approach to self-supervised learning.
\newblock \emph{Advances in neural information processing systems}, 33:\penalty0 21271--21284, 2020.

\bibitem[Hall(1987)]{hall1987representatives}
Philip Hall.
\newblock On representatives of subsets.
\newblock In \emph{Classic papers in Combinatorics}, pp.\  58--62. Springer, 1987.

\bibitem[He et~al.(2020)He, Fan, Wu, Xie, and Girshick]{he2020momentum}
Kaiming He, Haoqi Fan, Yuxin Wu, Saining Xie, and Ross Girshick.
\newblock Momentum contrast for unsupervised visual representation learning.
\newblock In \emph{2020 IEEE/CVF conference on computer vision and pattern recognition (CVPR)}, pp.\  9726--9735. IEEE, 2020.

\bibitem[He et~al.(2022)He, Chen, Xie, Li, Doll{\'a}r, and Girshick]{he2022masked}
Kaiming He, Xinlei Chen, Saining Xie, Yanghao Li, Piotr Doll{\'a}r, and Ross Girshick.
\newblock Masked autoencoders are scalable vision learners.
\newblock In \emph{2022 IEEE/CVF conference on computer vision and pattern recognition (CVPR)}, pp.\  15979--15988. IEEE, 2022.

\bibitem[Higgins et~al.(2017)Higgins, Matthey, Pal, Burgess, Glorot, Botvinick, Mohamed, and Lerchner]{higgins2017beta}
Irina Higgins, Loic Matthey, Arka Pal, Christopher Burgess, Xavier Glorot, Matthew Botvinick, Shakir Mohamed, and Alexander Lerchner.
\newblock beta-vae: Learning basic visual concepts with a constrained variational framework.
\newblock In \emph{International conference on learning representations}, 2017.

\bibitem[Higgins et~al.(2018)Higgins, Amos, Pfau, Racaniere, Matthey, Rezende, and Lerchner]{higgins2018towards}
Irina Higgins, David Amos, David Pfau, Sebastien Racaniere, Loic Matthey, Danilo Rezende, and Alexander Lerchner.
\newblock Towards a definition of disentangled representations.
\newblock \emph{arXiv preprint arXiv:1812.02230}, 2018.

\bibitem[Hinton \& Salakhutdinov(2006)Hinton and Salakhutdinov]{hinton2006reducing}
Geoffrey~E Hinton and Ruslan~R Salakhutdinov.
\newblock Reducing the dimensionality of data with neural networks.
\newblock \emph{science}, 313\penalty0 (5786):\penalty0 504--507, 2006.

\bibitem[Holland \& Welsch(1977)Holland and Welsch]{holland1977robust}
Paul~W Holland and Roy~E Welsch.
\newblock Robust regression using iteratively reweighted least-squares.
\newblock \emph{Communications in Statistics-theory and Methods}, 6\penalty0 (9):\penalty0 813--827, 1977.

\bibitem[Hsu et~al.(2023)Hsu, Dorrell, Whittington, Wu, and Finn]{hsu2023disentanglement}
Kyle Hsu, William Dorrell, James Whittington, Jiajun Wu, and Chelsea Finn.
\newblock Disentanglement via latent quantization.
\newblock \emph{Advances in Neural Information Processing Systems}, 36:\penalty0 45463--45488, 2023.

\bibitem[Jalali et~al.(2010)Jalali, Sanghavi, Ruan, and Ravikumar]{jalali2010dirty}
Ali Jalali, Sujay Sanghavi, Chao Ruan, and Pradeep Ravikumar.
\newblock A dirty model for multi-task learning.
\newblock \emph{Advances in neural information processing systems}, 23, 2010.

\bibitem[Jia et~al.(2021)Jia, Yang, Xia, Chen, Parekh, Pham, Le, Sung, Li, and Duerig]{jia2021scaling}
Chao Jia, Yinfei Yang, Ye~Xia, Yi-Ting Chen, Zarana Parekh, Hieu Pham, Quoc Le, Yun-Hsuan Sung, Zhen Li, and Tom Duerig.
\newblock Scaling up visual and vision-language representation learning with noisy text supervision.
\newblock In \emph{International conference on machine learning}, pp.\  4904--4916. PMLR, 2021.

\bibitem[Johnson et~al.(2017)Johnson, Hariharan, Van Der~Maaten, Fei-Fei, Lawrence~Zitnick, and Girshick]{johnson2017clevr}
Justin Johnson, Bharath Hariharan, Laurens Van Der~Maaten, Li~Fei-Fei, C~Lawrence~Zitnick, and Ross Girshick.
\newblock Clevr: A diagnostic dataset for compositional language and elementary visual reasoning.
\newblock In \emph{Proceedings of the IEEE conference on computer vision and pattern recognition}, pp.\  2901--2910, 2017.

\bibitem[Jun et~al.(2025)Jun, Park, Choo, Choi, and Hwang]{jun2025disentangling}
Youngjun Jun, Jiwoo Park, Kyobin Choo, Tae~Eun Choi, and Seong~Jae Hwang.
\newblock Disentangling disentangled representations: Towards improved latent units via diffusion models.
\newblock In \emph{2025 IEEE/CVF Winter Conference on Applications of Computer Vision (WACV)}, pp.\  3559--3569. IEEE, 2025.

\bibitem[Khemakhem et~al.(2020)Khemakhem, Kingma, Monti, and Hyvarinen]{khemakhem2020variational}
Ilyes Khemakhem, Diederik Kingma, Ricardo Monti, and Aapo Hyvarinen.
\newblock Variational autoencoders and nonlinear ica: A unifying framework.
\newblock In \emph{International conference on artificial intelligence and statistics}, pp.\  2207--2217. PMLR, 2020.

\bibitem[Kim \& Mnih(2018)Kim and Mnih]{kim2018disentangling}
Hyunjik Kim and Andriy Mnih.
\newblock Disentangling by factorising.
\newblock In \emph{International conference on machine learning}, pp.\  2649--2658. PMLR, 2018.

\bibitem[Klindt et~al.(2020)Klindt, Schott, Sharma, Ustyuzhaninov, Brendel, Bethge, and Paiton]{klindt2020towards}
David Klindt, Lukas Schott, Yash Sharma, Ivan Ustyuzhaninov, Wieland Brendel, Matthias Bethge, and Dylan Paiton.
\newblock Towards nonlinear disentanglement in natural data with temporal sparse coding.
\newblock \emph{arXiv preprint arXiv:2007.10930}, 2020.

\bibitem[Kumar et~al.(2017)Kumar, Sattigeri, and Balakrishnan]{kumar2017variational}
Abhishek Kumar, Prasanna Sattigeri, and Avinash Balakrishnan.
\newblock Variational inference of disentangled latent concepts from unlabeled observations.
\newblock \emph{arXiv preprint arXiv:1711.00848}, 2017.

\bibitem[Lachapelle et~al.(2022)Lachapelle, Rodriguez, Sharma, Everett, Le~Priol, Lacoste, and Lacoste-Julien]{lachapelle2022disentanglement}
S{\'e}bastien Lachapelle, Pau Rodriguez, Yash Sharma, Katie~E Everett, R{\'e}mi Le~Priol, Alexandre Lacoste, and Simon Lacoste-Julien.
\newblock Disentanglement via mechanism sparsity regularization: A new principle for nonlinear ica.
\newblock In \emph{Conference on Causal Learning and Reasoning}, pp.\  428--484. PMLR, 2022.

\bibitem[Lachapelle et~al.(2023)Lachapelle, Deleu, Mahajan, Mitliagkas, Bengio, Lacoste-Julien, and Bertrand]{lachapelle2023synergies}
S{\'e}bastien Lachapelle, Tristan Deleu, Divyat Mahajan, Ioannis Mitliagkas, Yoshua Bengio, Simon Lacoste-Julien, and Quentin Bertrand.
\newblock Synergies between disentanglement and sparsity: Generalization and identifiability in multi-task learning.
\newblock In \emph{International Conference on Machine Learning}, pp.\  18171--18206. PMLR, 2023.

\bibitem[Lachapelle et~al.(2024)Lachapelle, L{\'o}pez, Sharma, Everett, Priol, Lacoste, and Lacoste-Julien]{lachapelle2024nonparametric}
S{\'e}bastien Lachapelle, Pau~Rodr{\'\i}guez L{\'o}pez, Yash Sharma, Katie Everett, R{\'e}mi~Le Priol, Alexandre Lacoste, and Simon Lacoste-Julien.
\newblock Nonparametric partial disentanglement via mechanism sparsity: Sparse actions, interventions and sparse temporal dependencies.
\newblock \emph{arXiv preprint arXiv:2401.04890}, 2024.

\bibitem[Layne et~al.(2024)Layne, Hartford, Lachapelle, Blanchette, and Sridhar]{layne2024sparsity}
Elliot Layne, Jason Hartford, S{\'e}bastien Lachapelle, Mathieu Blanchette, and Dhanya Sridhar.
\newblock Sparsity regularization via tree-structured environments for disentangled representations.
\newblock \emph{arXiv preprint arXiv:2405.20482}, 2024.

\bibitem[Locatello et~al.(2019)Locatello, Bauer, Lucic, Raetsch, Gelly, Sch{\"o}lkopf, and Bachem]{locatello2019challenging}
Francesco Locatello, Stefan Bauer, Mario Lucic, Gunnar Raetsch, Sylvain Gelly, Bernhard Sch{\"o}lkopf, and Olivier Bachem.
\newblock Challenging common assumptions in the unsupervised learning of disentangled representations.
\newblock In \emph{international conference on machine learning}, pp.\  4114--4124. PMLR, 2019.

\bibitem[Locatello et~al.(2020{\natexlab{a}})Locatello, Poole, R{\"a}tsch, Sch{\"o}lkopf, Bachem, and Tschannen]{locatello2020weakly}
Francesco Locatello, Ben Poole, Gunnar R{\"a}tsch, Bernhard Sch{\"o}lkopf, Olivier Bachem, and Michael Tschannen.
\newblock Weakly-supervised disentanglement without compromises.
\newblock In \emph{International conference on machine learning}, pp.\  6348--6359. PMLR, 2020{\natexlab{a}}.

\bibitem[Locatello et~al.(2020{\natexlab{b}})Locatello, Weissenborn, Unterthiner, Mahendran, Heigold, Uszkoreit, Dosovitskiy, and Kipf]{locatello2020object}
Francesco Locatello, Dirk Weissenborn, Thomas Unterthiner, Aravindh Mahendran, Georg Heigold, Jakob Uszkoreit, Alexey Dosovitskiy, and Thomas Kipf.
\newblock Object-centric learning with slot attention.
\newblock \emph{Advances in neural information processing systems}, 33:\penalty0 11525--11538, 2020{\natexlab{b}}.

\bibitem[Maurer et~al.(2013)Maurer, Pontil, and Romera-Paredes]{maurer2013sparse}
Andreas Maurer, Massi Pontil, and Bernardino Romera-Paredes.
\newblock Sparse coding for multitask and transfer learning.
\newblock In \emph{International conference on machine learning}, pp.\  343--351. PMLR, 2013.

\bibitem[Moran et~al.(2021)Moran, Sridhar, Wang, and Blei]{moran2021identifiable}
Gemma~E Moran, Dhanya Sridhar, Yixin Wang, and David~M Blei.
\newblock Identifiable deep generative models via sparse decoding.
\newblock \emph{arXiv preprint arXiv:2110.10804}, 2021.

\bibitem[Oord et~al.(2018)Oord, Li, and Vinyals]{oord2018representation}
Aaron van~den Oord, Yazhe Li, and Oriol Vinyals.
\newblock Representation learning with contrastive predictive coding.
\newblock \emph{arXiv preprint arXiv:1807.03748}, 2018.

\bibitem[Quessard et~al.(2020)Quessard, Barrett, and Clements]{quessard2020learning}
Robin Quessard, Thomas Barrett, and William Clements.
\newblock Learning disentangled representations and group structure of dynamical environments.
\newblock \emph{Advances in Neural Information Processing Systems}, 33:\penalty0 19727--19737, 2020.

\bibitem[Radford et~al.(2019)Radford, Wu, Child, Luan, Amodei, Sutskever, et~al.]{radford2019language}
Alec Radford, Jeffrey Wu, Rewon Child, David Luan, Dario Amodei, Ilya Sutskever, et~al.
\newblock Language models are unsupervised multitask learners.
\newblock \emph{OpenAI blog}, 1\penalty0 (8):\penalty0 9, 2019.

\bibitem[Radford et~al.(2021)Radford, Kim, Hallacy, Ramesh, Goh, Agarwal, Sastry, Askell, Mishkin, Clark, et~al.]{radford2021learning}
Alec Radford, Jong~Wook Kim, Chris Hallacy, Aditya Ramesh, Gabriel Goh, Sandhini Agarwal, Girish Sastry, Amanda Askell, Pamela Mishkin, Jack Clark, et~al.
\newblock Learning transferable visual models from natural language supervision.
\newblock In \emph{International conference on machine learning}, pp.\  8748--8763. PMLR, 2021.

\bibitem[Rissanen(1978)]{rissanen1978modeling}
Jorma Rissanen.
\newblock Modeling by shortest data description.
\newblock \emph{Automatica}, 14\penalty0 (5):\penalty0 465--471, 1978.

\bibitem[Saunders et~al.(1998)Saunders, Gammerman, and Vovk]{saunders1998ridge}
Craig Saunders, Alex Gammerman, and Vladimir Vovk.
\newblock Ridge regression learning algorithm in dual variables.
\newblock In \emph{Proceedings of the Fifteenth International Conference on Machine Learning}, pp.\  515--521. Morgan Kaufmann, 1998.

\bibitem[Scardapane et~al.(2017)Scardapane, Comminiello, Hussain, and Uncini]{scardapane2017group}
Simone Scardapane, Danilo Comminiello, Amir Hussain, and Aurelio Uncini.
\newblock Group sparse regularization for deep neural networks.
\newblock \emph{Neurocomputing}, 241:\penalty0 81--89, 2017.

\bibitem[Shu et~al.(2019)Shu, Chen, Kumar, Ermon, and Poole]{shu2019weakly}
Rui Shu, Yining Chen, Abhishek Kumar, Stefano Ermon, and Ben Poole.
\newblock Weakly supervised disentanglement with guarantees.
\newblock \emph{arXiv preprint arXiv:1910.09772}, 2019.

\bibitem[Standley et~al.(2020)Standley, Zamir, Chen, Guibas, Malik, and Savarese]{standley2020tasks}
Trevor Standley, Amir Zamir, Dawn Chen, Leonidas Guibas, Jitendra Malik, and Silvio Savarese.
\newblock Which tasks should be learned together in multi-task learning?
\newblock In \emph{International conference on machine learning}, pp.\  9120--9132. PMLR, 2020.

\bibitem[Tibshirani(1996)]{tibshirani1996regression}
Robert Tibshirani.
\newblock Regression shrinkage and selection via the lasso.
\newblock \emph{Journal of the Royal Statistical Society Series B: Statistical Methodology}, 58\penalty0 (1):\penalty0 267--288, 1996.

\bibitem[Vapnik \& Chervonenkis(1971)Vapnik and Chervonenkis]{vapnik1971uniform}
VN~Vapnik and A~Ya Chervonenkis.
\newblock On the uniform convergence of relative frequencies of events to their probabilities.
\newblock \emph{Theory of Probability \& Its Applications}, 16\penalty0 (2):\penalty0 264--280, 1971.

\bibitem[Vincent et~al.(2008)Vincent, Larochelle, Bengio, and Manzagol]{vincent2008extracting}
Pascal Vincent, Hugo Larochelle, Yoshua Bengio, and Pierre-Antoine Manzagol.
\newblock Extracting and composing robust features with denoising autoencoders.
\newblock In \emph{Proceedings of the 25th international conference on Machine learning}, pp.\  1096--1103, 2008.

\bibitem[Xin et~al.(2022)Xin, Ghorbani, Gilmer, Garg, and Firat]{xin2022current}
Derrick Xin, Behrooz Ghorbani, Justin Gilmer, Ankush Garg, and Orhan Firat.
\newblock Do current multi-task optimization methods in deep learning even help?
\newblock \emph{Advances in neural information processing systems}, 35:\penalty0 13597--13609, 2022.

\bibitem[Yamada et~al.(2020)Yamada, Lindenbaum, Negahban, and Kluger]{yamada2020feature}
Yutaro Yamada, Ofir Lindenbaum, Sahand Negahban, and Yuval Kluger.
\newblock Feature selection using stochastic gates.
\newblock In \emph{International conference on machine learning}, pp.\  10648--10659. PMLR, 2020.

\bibitem[Yang et~al.(2022)Yang, Wang, Lu, and Zheng]{yang2022visual}
Tao Yang, Yuwang Wang, Yan Lu, and Nanning Zheng.
\newblock Visual concepts tokenization.
\newblock \emph{Advances in Neural Information Processing Systems}, 35:\penalty0 31571--31582, 2022.

\bibitem[Yang et~al.(2024)Yang, Lan, Lu, and Zheng]{yang2024diffusion}
Tao Yang, Cuiling Lan, Yan Lu, and Nanning Zheng.
\newblock Diffusion model with cross attention as an inductive bias for disentanglement.
\newblock \emph{Advances in Neural Information Processing Systems}, 37:\penalty0 82465--82492, 2024.

\bibitem[Zamir et~al.(2018)Zamir, Sax, Shen, Guibas, Malik, and Savarese]{zamir2018taskonomy}
Amir~R Zamir, Alexander Sax, William Shen, Leonidas~J Guibas, Jitendra Malik, and Silvio Savarese.
\newblock Taskonomy: Disentangling task transfer learning.
\newblock In \emph{Proceedings of the IEEE conference on computer vision and pattern recognition}, pp.\  3712--3722, 2018.

\bibitem[Zheng et~al.(2022)Zheng, Ng, and Zhang]{zheng2022identifiability}
Yujia Zheng, Ignavier Ng, and Kun Zhang.
\newblock On the identifiability of nonlinear ica: Sparsity and beyond.
\newblock \emph{Advances in neural information processing systems}, 35:\penalty0 16411--16422, 2022.

\end{thebibliography}
\bibliographystyle{iclr2027_conference}

\clearpage
\appendix
\section{Experimental details}
\label{sec:exp_details}

\subsection{Implementation details}
\label{subsec:imp}

\textbf{Implementation details of \methodname.}
We resize the image input to $192\times128$. The image is first processed by a ResNet-18 trunk without max-pooling (stride 16, $8\times12$ feature map, 512 channels). The feature vector is fed to a DETR-style decoder to produce $K=11$ learned tokens with $6$ transformer decoder layers ($256$ hidden units, $8$ heads). Each token is mapped by a two-layer MLP ($256$ hidden units) to $4096$-dimensional tokens, that we utilize for downstream task learning. 
The task loss is averaged over $4$ independent Bernoulli draws of the bits and masks. For reconstruction, we use the spatial-broadcast decoder from ~\citet{locatello2020object}. All algorithms are trained for $60$k steps with AdamW (weight decay $0.01$) with learning rate of $3\times10^{-4}$ after a linear warmup of $6$k steps. The sparsity penalty is switched on at step $10$k and ramped linearly to full weight over $6$k steps, the MI penalty is ramped over the first $6$k steps.

\paragraph{Baseline implementations.}
Table~\ref{tab:codes} lists the implementation of the baselines. \methodname and its three ablations uses binary latent, which first calculates the field probabilities $p=\sigma(z/\tau)$ with $\tau=0.3$ (fixed throughout training), and sampling a binary latent $b \sim \mathrm{Bernoulli}(p)$ with the straight-through gradient of $p$. For evaluation, we use the deterministic latent $\mathbbm{1}(z>0.5)$. 
For $\beta$-VAE and TC-VAE, we sample the latent from reparameterized Gaussian distribution $q(z\mid x)=\mathcal{N}(\mu,\sigma^2)$ , as in the original paper. Each method disentangles the representation via KL regularization
$\mathrm{KL}(q\,\|\,\mathcal{N}(0,I))$ and total correlation $\mathrm{TC}(z)$, where total correlation is estimated within the minibatch.

\begin{wraptable}{r}{0.3\textwidth}
\vspace{-1.0em}
\captionsetup{labelfont=footnotesize}
\caption{
\footnotesize
\textbf{Our modification is beneficial for PACS.}
}
\label{table:pacs}

\vspace{-0.5em}
\centering
\scalebox{0.72}
{

\begin{tabular*}{0.4\textwidth}{p{3.6cm} R{0.5cm}@{\hspace{0.05cm}}L{0.5cm}
}
\toprule
\multicolumn{1}{l}{\tt{Algorithm}} & \multicolumn{2}{c}{\makebox[1.05cm]{\tt{Matching Acc.}}} \\
\midrule
\tt{Original} & \tt{99} & {\tiny $\pm$\tt{1}} \\
\tt{Ours} & \tt{100} & {\tiny $\pm$\tt{0}} \\
\bottomrule
\end{tabular*}
}
\end{wraptable}

For PACS, we use the continuous latent without sampling, and use a per-task \emph{linear} heads. However, with the paper's inner loop ($30$ unrolled steps), we found that algorithm becomes highly unstable with our encoder due to the correlated latents. We instead apply kernel ridge regression~\citep{saunders1998ridge} with ridge coefficient of $0.01$, then $3$ IRLS~\citep{holland1977robust} iterations with the regularizer $\alpha\|\phi\|_1+\beta\sum_m\|\phi_{\cdot m}\|_2$ with $\alpha=\beta=0.01$. \rebuttal{To ensure our implementation is beneficial for PACS, we ran both solvers (original and ours) on a synthetic benchmark that satisfies PACS's own assumptions (since PACS is unstable with the CLEVR dataset): 8 binary factors per slot, entangled by a random linear mixing into 32 well-conditioned dimensions, over 6 slots, with count and exist tasks that are linear in the pooled factors. \Cref{table:pacs} shows that our modification of PACS is better than the original PACS.}

\rebuttal{
\paragraph{Calculating the matching accuracy.}
For continuous latents, each column is thresholded at 9 quantiles 2, 5, 10, 25, 50, 75, 90, 95, 98\%, both polarities allowed. A continuous code therefore has $9 \times 4096 \times 2 = 73,728$ candidates per factor bit, against $4096 \times 2 = 8,192$ for a binary code. This favours the continuous baselines. For assigning the tokens to objects, we first take the candidate whose per-scene count most often equals the ground-truth count of each factor. Then, we apply Hungarian matching to match slots to objects in each scene on the Hamming cost over these candidates over the $31$ factors.
}

\begin{wraptable}{r}{0.5\textwidth}
\captionsetup{labelfont=footnotesize}
\caption{
\footnotesize
\textbf{We can use validation accuracy for tuning.}
}
\label{table:validation}

\vspace{-0.5em}
\centering
\scalebox{0.72}
{

\begin{tabular*}{0.7\textwidth}{p{2.2cm} R{1.5cm}@{\hspace{0.05cm}}L{1.5cm}
R{1.5   cm}@{\hspace{0.05cm}}L{1.5cm}
}
\toprule
\multicolumn{1}{l}{\tt{MI weight}} & \multicolumn{2}{c}{\makebox[1.05cm]{\tt{Multi-task (Valid)}}} & \multicolumn{2}{c}{\makebox[1.05cm]{\tt{OOD Acc. (Test)}}} \\
\midrule
\tt{3e-7} & \tt{95} & {\tiny $\pm$\tt{1}} & \tt{89} & {\tiny $\pm$\tt{2}} \\
\tt{3e-6} & \tt{92} & {\tiny $\pm$\tt{7}} & \tt{86} & {\tiny $\pm$\tt{9}} \\
\midrule
\tt{\color{myblue}{1e-6}} & \tt{\color{myblue}{97}} & {\tiny $\pm$\tt{1}} & \tt{\color{myblue}{93}} & {\tiny $\pm$\tt{2}} \\
\bottomrule
\end{tabular*}
}
\vspace{-1.0em}
\end{wraptable}

\begin{table}[h]
\centering\small
\caption{\textbf{Implementation of baselines.} All algorithms share the same encoder, reconstruction loss and the optimization schedule. ST binary denotes straight-through Bernoulli sampling.}
\label{tab:codes}
\begin{tabular}{llllr}
\toprule
\textbf{Algorithm} & \textbf{Latent (per slot)} & \textbf{Masking} & \textbf{Disentanglement objectives} & \textbf{Batch} \\
\midrule
\methodname{} (ours) & ST binary & Stochastic masking & gate $L_0$ $2\!\times\!10^{-3}$, MI $10^{-6}$ & 64 \\
\midrule
w/o MI              & ST binary & Stochastic masking & gate $L_0$ $2\!\times\!10^{-3}$ & 64 \\
w/o sparsity        & ST binary & Stochastic masking & MI $10^{-6}$ & 64 \\
w/o MI \& sparsity  & ST binary & Stochastic masking & -- & 128 \\
\midrule
Vanilla             & Continuous  & none & -- & 128 \\
$\beta$-VAE         & Gaussian & none & KL, $\beta=10^{-5}$ & 128 \\
TC-VAE              & Gaussian & none & KL $10^{-4}$, TC $10^{-3}$ & 128 \\
PACS                & Continuous & Sparse linear heads & $\alpha=\beta=10^{-2}$ (IRLS) & 64 \\
\bottomrule
\end{tabular}
\end{table}

\rebuttal{
\textbf{Hyperparameter Search.} We tune only the method-specific penalty weights. Specifically,
for $\beta$-VAE, we sweep over $\beta \in \{10^{-5}, 10^{-4}, 10^{-3}, 10^{-2}, 10^{-1}\}$. For TC-VAE, we sweep over TC weight $\gamma \in \{10^{-3}, 10^{-2}, 10^{-1}, 1\}$ and KL coefficient $\in \{10^{-3}$, $10^{-4}\}$. For PACS, we sweep over $\alpha, \beta \in \{10^{-3}, 10^{-2}, 10^{-1}\}$. For DTS, we sweep over the MI weight $\in [3 \cdot 10^{-8}, 3 \cdot 10^{-5}]$. We choose the best hyperparameter with the highest test-time accuracy for each methods. 
}

\rebuttal{
However, selecting hyperparameters based on test accuracy is not a valid strategy, as test labels are unavailable in real-world settings. Fortunately, we found that tuning DTS using validation accuracy yields exactly the same hyperparameter choice, as shown in \Cref{table:validation}. We therefore recommend tuning the hyperparameter of DTS based on validation accuracy during multi-task learning. Please note that the validation accuracy we used is different from the validation data from the downstream learning results; this is the validation accuracy from the multi-task learning, so we can tune it without doing the downstream learning.
}

\subsection{Dataset for Representation Learning}
\label{subsec:dataset}

\textbf{Scene generation.} 
All Stage-1 training uses synthetic CLEVR-style scenes rendered with the CLEVR Blender pipeline and
down-sampled to $192\times128$ RGB. A scene contains between 3 and 10 objects (mean $6.5$); each object is
described by a state vector
\[
  (\mathrm{presence},\ \mathrm{shape},\ \mathrm{color},\ \mathrm{size},\ \mathrm{material},\ x,\ y),
\]
with shape $\in \{\text{cube},\text{sphere},\text{cylinder}\}$, color $\in$ 8 CLEVR colors, size $\in\{\text{large},\text{small}\}$, material $\in\{\text{rubber},\text{metal}\}$, and image-plane position $(x,y)\in[0.2,0.8]^2$ (continuous). Attribute values are sampled uniformly and independently per object. The dataset consists of $1$M scenes and we use $5$k scene for calculating the matching accuracy (\Cref{table:state_recovery}). For the task programs, positions are quantized to $8$ grids, so these 7 attributes can be described $1+8+3+2+2+8+8=32$ values.

\textbf{Task generation.} 
Task is generated from a bank of $3072$ functional programs instantiated from the CLEVR question DSL
(Table~\ref{tab:task_families}). 
Programs are built from \emph{conjunctive filters} $f=\bigwedge_{a\in A_f}[\text{attr}_a=v_a]$ over the six attributes, each filter holding one or two literals. A task carries a primary filter $f_1$ (1--2 literals) and, depending on the family, a second filter $f_2$ (0 or 1 literals, applied to \texttt{hop} and \texttt{same} families) or a base filter $f_B$ (1 or 2 literals, the second operand of \texttt{or} and \texttt{cmp} families), a spatial relation, a queried attribute, or a comparison operator. We restrict each task to be depend at most three distinct attributes, thus depending on at most $24$ values (among $32$ values) from the disentangled representation.

\begin{table}[h!]
\centering
\caption{\textbf{Twelve CLEVR-program task families in the task bank.} Adapted from the CLEVR question generation templates, each task is a functional program over object attributes (\emph{color}, \emph{shape}, \emph{size}, \emph{material}) and grid positions (\emph{posX}, \emph{posY}). Filters constrain up to \texttt{max\_attrs}$=3$ attributes. A bank of $3072$ instances is sampled (uniformly across families).}
\label{tab:task_families}
\small
\setlength{\tabcolsep}{5pt}
\renewcommand{\arraystretch}{1.25}
\begin{tabular}{@{}l p{4.0cm} p{1.2cm} p{1.2cm} >{\itshape}p{4.3cm}@{}}
\toprule
\textbf{Family} & \textbf{Description} & \textbf{Answer} & \textbf{\# tasks} & \textbf{\upshape Example question} \\
\midrule
\multicolumn{5}{@{}l}{\textbf{Zero-hop}:  filter $\rightarrow$ count / exist / query} \\
\midrule
\texttt{zh\_count} & Count objects matching a filter            & int 0--10 & 263 & How many small spheres are there? \\
\texttt{zh\_exist} & Whether any object matches the filter       & yes/no    & 262 & Are there any large spheres? \\
\texttt{zh\_query} & Attribute of the unique matching object     & attr.\ val & 250 & What size is the purple object? \\
\midrule
\multicolumn{5}{@{}l}{\textbf{One-hop}: anchor $\rightarrow$ relate (direction) $\rightarrow$ filter} \\
\midrule
\texttt{hop\_count} & Count filtered objects in a direction from a unique anchor & int 0--10 & 241 & How many objects are below the green object? \\
\texttt{hop\_exist} & Whether such a related object exists         & yes/no    & 277 & Is there a small object below the purple object? \\
\texttt{hop\_query} & Attribute of the unique related object       & attr.\ val & 271 & What shape is the object below the cylinder? \\
\midrule
\multicolumn{5}{@{}l}{\textbf{Same-attribute}: anchor $\rightarrow$ same-attr set $\rightarrow$ filter} \\
\midrule
\texttt{same\_count} & Among objects sharing an attribute with the anchor, count matches & int 0--10 & 255 & How many cylinders have the same color as the gray cube? \\
\texttt{same\_exist} & Whether such a same-attribute object exists  & yes/no    & 233 & Is there a brown object with the same shape as the gray cube? \\
\midrule
\multicolumn{5}{@{}l}{\textbf{Disjunction}: union of two filters} \\
\midrule
\texttt{or\_count} & Count objects matching filter A or B          & int 0--10 & 248 & How many objects are brown spheres or gray spheres? \\
\texttt{or\_exist} & Whether any object matches A or B             & yes/no    & 255 & Are there any gray cubes or spheres? \\
\midrule
\multicolumn{5}{@{}l}{\textbf{Comparison}: compare two subprograms} \\
\midrule
\texttt{cmp\_int}  & Compare two object counts (more / fewer / equal) & yes/no & 275 & Are there more cylinders than small objects? \\
\texttt{cmp\_attr} & Whether two unique anchors share an attribute value & yes/no & 242 & Do the yellow cylinder and the yellow object have the same color? \\
\midrule
\multicolumn{3}{@{}l}{\textbf{Total}} & \textbf{3072} & \\
\bottomrule
\end{tabular}
\end{table}

\subsection{Dataset for Downstream Task Learning}
\label{subsec:dataset_downstream}

\textbf{Correlation datasets.}
We generate $15$ datasets of $10$k scenes each, to satisfy a spurious correlation (Table~\ref{tab:corr}). Ten datasets cover the attribute pairs of the ontology in both directions (shape$~\rightarrow~$material, shape$~\rightarrow~$size, color$~\rightarrow~$shape,
color$~\rightarrow~$size, size$~\rightarrow~$material, material$~\rightarrow~$color, size$~\rightarrow~$shape, color$~\rightarrow~$material) and the two continuous
attributes (shape$~\rightarrow~$position, color$~\rightarrow~$position); \texttt{multi2} and \texttt{multi3} impose two and three
simultaneous rules; \texttt{cube\_region} is a two-way rule (cube $\Leftrightarrow$ a fixed position region); and
\texttt{cube\_gray} and \texttt{cube\_red} are the shape$~\rightarrow~$color rules found adversarial for sparse codes in
preliminary experiments. Each dataset is split into $8$k training and $2$k validation scenes, with a test set of $2$k scenes from the unconstrained distribution, where the rule
no longer holds.

\textbf{Tasks.}
For every dataset we instantiate five tasks from a fixed template (Table~\ref{tab:corr}): (i) \emph{antecedent count}, (ii) \emph{consequent count}, (iii) antecedent with an unrelated literal, (iv) \emph{negated conjunction}, and (v)~a \emph{spatial relation}. Tasks (i), (ii) are linear in the per-object literals, while (iii), (iv) and (v) are not. 
Together, we utilize $70$ (dataset, task) pairs, $25$ linear tasks and $45$ nonlinear tasks. 

\begin{table}[h]
\centering\scriptsize
\setlength{\tabcolsep}{4pt}
\caption{\textbf{Correlated datasets and their downstream tasks}. Every task is to count the number of objects that satisifies the condition stated in the table.}
\label{tab:corr}
\begin{tabular}{lllllll}
\toprule
\textbf{Dataset} & \textbf{Rules} & \textbf{Antecedent} & \textbf{Consequent} & \textbf{Conjunction} & \textbf{Negated} & \textbf{Relation} \\
\midrule
\texttt{sphere\_metal} & sphere $\to$ metal & sphere & metal & small sphere & sphere $\wedge\neg$red & left of sphere \\
\texttt{cyl\_small}    & cylinder $\to$ small & cylinder & small & metal cylinder & cylinder $\wedge\neg$blue & left of cylinder \\
\texttt{red\_cube}     & red $\to$ cube & red & cube & small red & red $\wedge\neg x{=}0$ & left of red \\
\texttt{blue\_large}   & blue $\to$ large & blue & large & metal blue & blue $\wedge\neg$cube & left of blue \\
\texttt{small\_rubber} & small $\to$ rubber & small & rubber & small cube & small $\wedge\neg$green & left of small \\
\texttt{metal\_purple} & metal $\to$ purple & metal & purple & metal sphere & metal $\wedge\neg$sphere & left of metal \\
\texttt{cube\_left}    & cube $\to$ left half & cube & -- & small cube & cube $\wedge\neg$red & left of cube \\
\texttt{green\_front}  & green $\to$ front half & green & -- & small green & green $\wedge\neg$cylinder & left of green \\
\texttt{large\_cyl}    & large $\to$ cylinder & large & cylinder & red large & large $\wedge\neg$yellow & left of large \\
\texttt{yellow\_metal} & yellow $\to$ metal & yellow & metal & small yellow & yellow $\wedge\neg$sphere & left of yellow \\
\texttt{multi2}        & sphere $\to$ blue; large $\to$ metal & sphere; large & -- & large sphere & sphere $\wedge\neg x{=}0$ & left of sphere \\
\texttt{multi3}        & cube $\to$ gray; small $\to$ metal; red $\to$ left & cube; small; red & -- & small cube & cube $\wedge\neg$small & left of cube \\
\texttt{cube\_gray}    & cube $\to$ gray & cube & gray & small metal cube & cube $\wedge\neg$small & left of cube \\
\texttt{cube\_region}  & cube $\Leftrightarrow$ ($x{=}7$ or $y{=}0$) & cube & -- & small cube & cube $\wedge\neg$red & left of cube \\
\texttt{cube\_red}     & cube $\to$ red & cube & red & small cube & cube $\wedge\neg$small & left of cube \\
\bottomrule
\end{tabular}
\end{table}

\subsection{Algorithm for Downstream Task Learning}
\label{subsec:downstream_algo}

To tackle the local optima problem of our method in single-task setting, we search over various initialization and choose the best one with its sparsity and validation accuracy (we do not use the test set \rebuttal{for the downstream learning algorithm}). Specifically, We search with a population of $128$ readouts trained jointly, each with a learnable stochastic binary gate over the fields (straight-through Bernoulli, gate probabilities initialized at $0.5$, gate learning rate $0.03$) and a sparsity penalty $\lambda\in\{2,4,8,16,32,64,128,256\}\times10^{-4}$, 16 random initializations per $\lambda$. For the gated codes, we prune out the dimensions that never had non-zero masking during representation learning. \rebuttal{After pruning, we have around $94$ of $4096$ dimensions remaining and $1$-$5$ dimensions per factor for \methodname. For selecting the candidate from multiple rollouts, we select the smallest support whose validation accuracy is over $H - 0.5$, where H is the validation accuracy (percentage) of a readout that uses the full code.}

For vanilla, $\beta$-VAE, TC-VAE, DTS, and all DTS ablations, we freeze the learned representation and use exactly the same downstream architecture and optimization procedure. Thus, differences among these methods isolate the learned representation. PACS is the sole exception because its method specifically requires a sparse linear predictor. We use an adapted solver for PACS because its original unrolled inner-loop optimization is unstable in our CLEVR setting; our replacement provides a stronger PACS baseline.



\clearpage
\section{Complete Numerical Results}
\label{sec:number_results}

For completeness, we provide the full per-task results for  \Cref{table:downstream,table:learningrule_ablation,table:ablation} in \Cref{table:standard_full,table:learningrule_full,table:ablation_full}. The results are averaged over $4$ seeds and we report the test accuracy and the size of the dependent factors for each tasks.  We highlight the number with the best test accuracy.

\begin{table}[h!]
\caption{
\footnotesize
\textbf{Complete results on downstream tasks.} 
}
\label{table:standard_full}

\vspace{-0.5em}
\centering
\scalebox{0.6}
{
\begin{tabular}{ll *{5}{r@{}l}}
\toprule
\multicolumn{1}{l}{\tt{Dataset}} & \multicolumn{1}{l}{\tt{Task}} & \multicolumn{2}{c}{\makebox[1.15cm]{\tt{Vanilla}}} & \multicolumn{2}{c}{\makebox[1.15cm]{\tt{$\beta$-VAE}}} & \multicolumn{2}{c}{\makebox[1.15cm]{\tt{TC-VAE}}} & \multicolumn{2}{c}{\makebox[1.15cm]{\tt{PACS}}} & \multicolumn{2}{c}{\makebox[1.15cm]{\tt{\color{myblue}{\methodname}}}} \\
\midrule
\tt{sphere\_metal} & \tt{sphere} & \tt{97} & {\tiny \tt{(12)}} & \tt{83} & {\tiny \tt{(1034)}} & \tt{78} & {\tiny \tt{(1032)}} & \tt{\color{myblue}{100}} & {\tiny \tt{(1)}} & \tt{98} & {\tiny \tt{(5)}} \\
 & \tt{metal obj.} & \tt{98} & {\tiny \tt{(16)}} & \tt{98} & {\tiny \tt{(2059)}} & \tt{96} & {\tiny \tt{(1034)}} & \tt{\color{myblue}{100}} & {\tiny \tt{(5)}} & \tt{98} & {\tiny \tt{(6)}} \\
 & \tt{small sphere} & \tt{96} & {\tiny \tt{(14)}} & \tt{91} & {\tiny \tt{(1034)}} & \tt{95} & {\tiny \tt{(7)}} & \tt{65} & {\tiny \tt{(1026)}} & \tt{\color{myblue}{99}} & {\tiny \tt{(6)}} \\
 & \tt{sphere $\neg$red} & \tt{97} & {\tiny \tt{(16)}} & \tt{78} & {\tiny \tt{(20)}} & \tt{66} & {\tiny \tt{(2053)}} & \tt{80} & {\tiny \tt{(5)}} & \tt{\color{myblue}{99}} & {\tiny \tt{(6)}} \\
 & \tt{left of sphere} & \tt{\color{myblue}{94}} & {\tiny \tt{(3079)}} & \tt{88} & {\tiny \tt{(2060)}} & \tt{81} & {\tiny \tt{(4096)}} & \tt{51} & {\tiny \tt{(1025)}} & \tt{90} & {\tiny \tt{(9)}} \\
\midrule
\tt{cyl\_small} & \tt{cyl} & \tt{96} & {\tiny \tt{(1034)}} & \tt{85} & {\tiny \tt{(1038)}} & \tt{63} & {\tiny \tt{(2054)}} & \tt{\color{myblue}{99}} & {\tiny \tt{(1)}} & \tt{98} & {\tiny \tt{(5)}} \\
 & \tt{small obj.} & \tt{99} & {\tiny \tt{(18)}} & \tt{99} & {\tiny \tt{(2057)}} & \tt{96} & {\tiny \tt{(2054)}} & \tt{\color{myblue}{100}} & {\tiny \tt{(6)}} & \tt{98} & {\tiny \tt{(6)}} \\
 & \tt{metal cyl} & \tt{96} & {\tiny \tt{(15)}} & \tt{96} & {\tiny \tt{(15)}} & \tt{76} & {\tiny \tt{(12)}} & \tt{61} & {\tiny \tt{(2)}} & \tt{\color{myblue}{99}} & {\tiny \tt{(6)}} \\
 & \tt{cyl $\neg$blue} & \tt{\color{myblue}{98}} & {\tiny \tt{(18)}} & \tt{92} & {\tiny \tt{(2057)}} & \tt{63} & {\tiny \tt{(3074)}} & \tt{81} & {\tiny \tt{(4)}} & \tt{\color{myblue}{98}} & {\tiny \tt{(7)}} \\
 & \tt{left of cyl} & \tt{\color{myblue}{95}} & {\tiny \tt{(3079)}} & \tt{87} & {\tiny \tt{(2060)}} & \tt{77} & {\tiny \tt{(4096)}} & \tt{49} & {\tiny \tt{(1)}} & \tt{89} & {\tiny \tt{(10)}} \\
\midrule
\tt{red\_cube} & \tt{red obj.} & \tt{97} & {\tiny \tt{(9)}} & \tt{98} & {\tiny \tt{(12)}} & \tt{92} & {\tiny \tt{(1030)}} & \tt{\color{myblue}{100}} & {\tiny \tt{(1)}} & \tt{99} & {\tiny \tt{(4)}} \\
 & \tt{cube} & \tt{98} & {\tiny \tt{(14)}} & \tt{97} & {\tiny \tt{(2056)}} & \tt{95} & {\tiny \tt{(1034)}} & \tt{\color{myblue}{99}} & {\tiny \tt{(1)}} & \tt{97} & {\tiny \tt{(4)}} \\
 & \tt{small red obj.} & \tt{95} & {\tiny \tt{(10)}} & \tt{97} & {\tiny \tt{(12)}} & \tt{94} & {\tiny \tt{(1029)}} & \tt{78} & {\tiny \tt{(2)}} & \tt{\color{myblue}{99}} & {\tiny \tt{(5)}} \\
 & \tt{red obj. $\neg$x-bin 0} & \tt{97} & {\tiny \tt{(11)}} & \tt{94} & {\tiny \tt{(16)}} & \tt{92} & {\tiny \tt{(2053)}} & \tt{93} & {\tiny \tt{(1)}} & \tt{\color{myblue}{98}} & {\tiny \tt{(5)}} \\
 & \tt{left of red} & \tt{\color{myblue}{95}} & {\tiny \tt{(4096)}} & \tt{90} & {\tiny \tt{(4096)}} & \tt{84} & {\tiny \tt{(4096)}} & \tt{60} & {\tiny \tt{(4)}} & \tt{91} & {\tiny \tt{(32)}} \\
\midrule
\tt{blue\_large} & \tt{blue obj.} & \tt{99} & {\tiny \tt{(8)}} & \tt{97} & {\tiny \tt{(10)}} & \tt{93} & {\tiny \tt{(1029)}} & \tt{\color{myblue}{100}} & {\tiny \tt{(1)}} & \tt{99} & {\tiny \tt{(3)}} \\
 & \tt{large obj.} & \tt{99} & {\tiny \tt{(14)}} & \tt{99} & {\tiny \tt{(2056)}} & \tt{97} & {\tiny \tt{(10)}} & \tt{\color{myblue}{100}} & {\tiny \tt{(1)}} & \tt{99} & {\tiny \tt{(6)}} \\
 & \tt{blue metal obj.} & \tt{98} & {\tiny \tt{(9)}} & \tt{98} & {\tiny \tt{(10)}} & \tt{95} & {\tiny \tt{(1028)}} & \tt{79} & {\tiny \tt{(2)}} & \tt{\color{myblue}{99}} & {\tiny \tt{(5)}} \\
 & \tt{blue obj. $\neg$cube} & \tt{97} & {\tiny \tt{(8)}} & \tt{95} & {\tiny \tt{(11)}} & \tt{86} & {\tiny \tt{(1029)}} & \tt{79} & {\tiny \tt{(2)}} & \tt{\color{myblue}{99}} & {\tiny \tt{(5)}} \\
 & \tt{left of blue} & \tt{\color{myblue}{95}} & {\tiny \tt{(3079)}} & \tt{89} & {\tiny \tt{(3079)}} & \tt{87} & {\tiny \tt{(4096)}} & \tt{60} & {\tiny \tt{(4)}} & \tt{91} & {\tiny \tt{(8)}} \\
\midrule
\tt{small\_rubber} & \tt{small obj.} & \tt{90} & {\tiny \tt{(18)}} & \tt{88} & {\tiny \tt{(2057)}} & \tt{62} & {\tiny \tt{(11)}} & \tt{\color{myblue}{99}} & {\tiny \tt{(3)}} & \tt{98} & {\tiny \tt{(6)}} \\
 & \tt{rubber obj.} & \tt{95} & {\tiny \tt{(20)}} & \tt{91} & {\tiny \tt{(3078)}} & \tt{87} & {\tiny \tt{(1036)}} & \tt{\color{myblue}{98}} & {\tiny \tt{(4)}} & \tt{97} & {\tiny \tt{(5)}} \\
 & \tt{small cube} & \tt{96} & {\tiny \tt{(18)}} & \tt{96} & {\tiny \tt{(1037)}} & \tt{86} & {\tiny \tt{(8)}} & \tt{62} & {\tiny \tt{(2)}} & \tt{\color{myblue}{97}} & {\tiny \tt{(6)}} \\
 & \tt{small obj. $\neg$green} & \tt{95} & {\tiny \tt{(1038)}} & \tt{86} & {\tiny \tt{(1042)}} & \tt{68} & {\tiny \tt{(2055)}} & \tt{75} & {\tiny \tt{(5)}} & \tt{\color{myblue}{98}} & {\tiny \tt{(7)}} \\
 & \tt{left of small} & \tt{\color{myblue}{95}} & {\tiny \tt{(3078)}} & \tt{90} & {\tiny \tt{(2058)}} & \tt{89} & {\tiny \tt{(4096)}} & \tt{63} & {\tiny \tt{(2048)}} & \tt{93} & {\tiny \tt{(9)}} \\
\midrule
\tt{metal\_purple} & \tt{metal obj.} & \tt{54} & {\tiny \tt{(1033)}} & \tt{61} & {\tiny \tt{(2057)}} & \tt{48} & {\tiny \tt{(1030)}} & \tt{48} & {\tiny \tt{(5)}} & \tt{\color{myblue}{98}} & {\tiny \tt{(5)}} \\
 & \tt{purple obj.} & \tt{36} & {\tiny \tt{(14)}} & \tt{49} & {\tiny \tt{(22)}} & \tt{58} & {\tiny \tt{(1030)}} & \tt{\color{myblue}{100}} & {\tiny \tt{(1)}} & \tt{99} & {\tiny \tt{(6)}} \\
 & \tt{metal sphere} & \tt{91} & {\tiny \tt{(11)}} & \tt{88} & {\tiny \tt{(11)}} & \tt{79} & {\tiny \tt{(2052)}} & \tt{48} & {\tiny \tt{(4)}} & \tt{\color{myblue}{99}} & {\tiny \tt{(7)}} \\
 & \tt{metal obj. $\neg$sphere} & \tt{\color{myblue}{86}} & {\tiny \tt{(14)}} & \tt{74} & {\tiny \tt{(3076)}} & \tt{57} & {\tiny \tt{(2053)}} & \tt{24} & {\tiny \tt{(4)}} & \tt{78} & {\tiny \tt{(7)}} \\
 & \tt{left of metal} & \tt{\color{myblue}{93}} & {\tiny \tt{(2060)}} & \tt{89} & {\tiny \tt{(3076)}} & \tt{82} & {\tiny \tt{(4096)}} & \tt{59} & {\tiny \tt{(1025)}} & \tt{90} & {\tiny \tt{(8)}} \\
\midrule
\tt{cube\_left} & \tt{cube} & \tt{86} & {\tiny \tt{(14)}} & \tt{84} & {\tiny \tt{(1036)}} & \tt{61} & {\tiny \tt{(10)}} & \tt{\color{myblue}{99}} & {\tiny \tt{(1)}} & \tt{97} & {\tiny \tt{(5)}} \\
 & \tt{small cube} & \tt{92} & {\tiny \tt{(16)}} & \tt{87} & {\tiny \tt{(1035)}} & \tt{74} & {\tiny \tt{(9)}} & \tt{62} & {\tiny \tt{(2)}} & \tt{\color{myblue}{97}} & {\tiny \tt{(6)}} \\
 & \tt{cube $\neg$red} & \tt{86} & {\tiny \tt{(1034)}} & \tt{82} & {\tiny \tt{(1038)}} & \tt{69} & {\tiny \tt{(1031)}} & \tt{77} & {\tiny \tt{(3)}} & \tt{\color{myblue}{97}} & {\tiny \tt{(6)}} \\
 & \tt{left of cube} & \tt{\color{myblue}{77}} & {\tiny \tt{(2058)}} & \tt{76} & {\tiny \tt{(1038)}} & \tt{70} & {\tiny \tt{(3076)}} & \tt{51} & {\tiny \tt{(1)}} & \tt{75} & {\tiny \tt{(29)}} \\
\midrule
\tt{green\_front} & \tt{green obj.} & \tt{96} & {\tiny \tt{(8)}} & \tt{97} & {\tiny \tt{(11)}} & \tt{96} & {\tiny \tt{(1028)}} & \tt{\color{myblue}{100}} & {\tiny \tt{(1)}} & \tt{99} & {\tiny \tt{(4)}} \\
 & \tt{small green obj.} & \tt{97} & {\tiny \tt{(9)}} & \tt{94} & {\tiny \tt{(11)}} & \tt{96} & {\tiny \tt{(1028)}} & \tt{78} & {\tiny \tt{(2)}} & \tt{\color{myblue}{99}} & {\tiny \tt{(5)}} \\
 & \tt{green obj. $\neg$cyl} & \tt{96} & {\tiny \tt{(8)}} & \tt{95} & {\tiny \tt{(10)}} & \tt{95} & {\tiny \tt{(1030)}} & \tt{78} & {\tiny \tt{(1025)}} & \tt{\color{myblue}{99}} & {\tiny \tt{(6)}} \\
 & \tt{left of green} & \tt{\color{myblue}{95}} & {\tiny \tt{(3081)}} & \tt{88} & {\tiny \tt{(3080)}} & \tt{87} & {\tiny \tt{(4096)}} & \tt{59} & {\tiny \tt{(6)}} & \tt{92} & {\tiny \tt{(9)}} \\
\midrule
\tt{large\_cyl} & \tt{large obj.} & \tt{89} & {\tiny \tt{(12)}} & \tt{82} & {\tiny \tt{(1034)}} & \tt{71} & {\tiny \tt{(8)}} & \tt{\color{myblue}{100}} & {\tiny \tt{(1)}} & \tt{99} & {\tiny \tt{(4)}} \\
 & \tt{cyl} & \tt{86} & {\tiny \tt{(18)}} & \tt{73} & {\tiny \tt{(1038)}} & \tt{78} & {\tiny \tt{(1034)}} & \tt{\color{myblue}{99}} & {\tiny \tt{(1)}} & \tt{84} & {\tiny \tt{(6)}} \\
 & \tt{large red obj.} & \tt{96} & {\tiny \tt{(9)}} & \tt{90} & {\tiny \tt{(9)}} & \tt{95} & {\tiny \tt{(1028)}} & \tt{74} & {\tiny \tt{(1)}} & \tt{\color{myblue}{100}} & {\tiny \tt{(5)}} \\
 & \tt{large obj. $\neg$yellow} & \tt{97} & {\tiny \tt{(15)}} & \tt{80} & {\tiny \tt{(1038)}} & \tt{93} & {\tiny \tt{(2053)}} & \tt{70} & {\tiny \tt{(4)}} & \tt{\color{myblue}{99}} & {\tiny \tt{(7)}} \\
 & \tt{left of large} & \tt{\color{myblue}{95}} & {\tiny \tt{(4096)}} & \tt{89} & {\tiny \tt{(3076)}} & \tt{88} & {\tiny \tt{(4096)}} & \tt{68} & {\tiny \tt{(1025)}} & \tt{90} & {\tiny \tt{(8)}} \\
\midrule
\tt{yellow\_metal} & \tt{yellow obj.} & \tt{98} & {\tiny \tt{(9)}} & \tt{98} & {\tiny \tt{(10)}} & \tt{97} & {\tiny \tt{(5)}} & \tt{\color{myblue}{100}} & {\tiny \tt{(1)}} & \tt{99} & {\tiny \tt{(3)}} \\
 & \tt{metal obj.} & \tt{98} & {\tiny \tt{(19)}} & \tt{99} & {\tiny \tt{(1039)}} & \tt{96} & {\tiny \tt{(1034)}} & \tt{\color{myblue}{100}} & {\tiny \tt{(5)}} & \tt{98} & {\tiny \tt{(5)}} \\
 & \tt{small yellow obj.} & \tt{97} & {\tiny \tt{(9)}} & \tt{98} & {\tiny \tt{(11)}} & \tt{98} & {\tiny \tt{(1028)}} & \tt{78} & {\tiny \tt{(2)}} & \tt{\color{myblue}{99}} & {\tiny \tt{(5)}} \\
 & \tt{yellow obj. $\neg$sphere} & \tt{98} & {\tiny \tt{(10)}} & \tt{95} & {\tiny \tt{(12)}} & \tt{93} & {\tiny \tt{(8)}} & \tt{78} & {\tiny \tt{(2)}} & \tt{\color{myblue}{99}} & {\tiny \tt{(5)}} \\
 & \tt{left of yellow} & \tt{\color{myblue}{96}} & {\tiny \tt{(4096)}} & \tt{91} & {\tiny \tt{(3078)}} & \tt{89} & {\tiny \tt{(4096)}} & \tt{59} & {\tiny \tt{(8)}} & \tt{92} & {\tiny \tt{(9)}} \\
\midrule
\tt{multi2} & \tt{sphere} & \tt{80} & {\tiny \tt{(11)}} & \tt{77} & {\tiny \tt{(1035)}} & \tt{57} & {\tiny \tt{(1031)}} & \tt{\color{myblue}{100}} & {\tiny \tt{(1)}} & \tt{78} & {\tiny \tt{(5)}} \\
 & \tt{large obj.} & \tt{95} & {\tiny \tt{(13)}} & \tt{81} & {\tiny \tt{(1033)}} & \tt{78} & {\tiny \tt{(8)}} & \tt{\color{myblue}{100}} & {\tiny \tt{(1)}} & \tt{\color{myblue}{99}} & {\tiny \tt{(4)}} \\
 & \tt{large sphere} & \tt{78} & {\tiny \tt{(10)}} & \tt{80} & {\tiny \tt{(9)}} & \tt{74} & {\tiny \tt{(6)}} & \tt{64} & {\tiny \tt{(4)}} & \tt{\color{myblue}{100}} & {\tiny \tt{(6)}} \\
 & \tt{sphere $\neg$x-bin 0} & \tt{85} & {\tiny \tt{(1034)}} & \tt{67} & {\tiny \tt{(2057)}} & \tt{42} & {\tiny \tt{(3074)}} & \tt{71} & {\tiny \tt{(3)}} & \tt{\color{myblue}{95}} & {\tiny \tt{(8)}} \\
 & \tt{left of sphere} & \tt{\color{myblue}{93}} & {\tiny \tt{(3078)}} & \tt{86} & {\tiny \tt{(4096)}} & \tt{64} & {\tiny \tt{(4096)}} & \tt{50} & {\tiny \tt{(1025)}} & \tt{75} & {\tiny \tt{(9)}} \\
\midrule
\tt{multi3} & \tt{cube} & \tt{71} & {\tiny \tt{(13)}} & \tt{78} & {\tiny \tt{(2056)}} & \tt{48} & {\tiny \tt{(10)}} & \tt{\color{myblue}{98}} & {\tiny \tt{(1)}} & \tt{62} & {\tiny \tt{(5)}} \\
 & \tt{small obj.} & \tt{90} & {\tiny \tt{(1036)}} & \tt{93} & {\tiny \tt{(3076)}} & \tt{79} & {\tiny \tt{(1032)}} & \tt{\color{myblue}{99}} & {\tiny \tt{(2)}} & \tt{95} & {\tiny \tt{(5)}} \\
 & \tt{small cube} & \tt{77} & {\tiny \tt{(13)}} & \tt{\color{myblue}{85}} & {\tiny \tt{(2053)}} & \tt{54} & {\tiny \tt{(9)}} & \tt{56} & {\tiny \tt{(3)}} & \tt{71} & {\tiny \tt{(8)}} \\
 & \tt{cube $\neg$small} & \tt{86} & {\tiny \tt{(9)}} & \tt{92} & {\tiny \tt{(11)}} & \tt{81} & {\tiny \tt{(1030)}} & \tt{61} & {\tiny \tt{(4)}} & \tt{\color{myblue}{99}} & {\tiny \tt{(6)}} \\
 & \tt{left of cube} & \tt{\color{myblue}{91}} & {\tiny \tt{(2060)}} & \tt{85} & {\tiny \tt{(3078)}} & \tt{64} & {\tiny \tt{(4096)}} & \tt{47} & {\tiny \tt{(2)}} & \tt{89} & {\tiny \tt{(8)}} \\
\midrule
\tt{cube\_gray10k} & \tt{cube} & \tt{79} & {\tiny \tt{(12)}} & \tt{77} & {\tiny \tt{(2054)}} & \tt{45} & {\tiny \tt{(1033)}} & \tt{\color{myblue}{98}} & {\tiny \tt{(1)}} & \tt{55} & {\tiny \tt{(6)}} \\
 & \tt{gray obj.} & \tt{64} & {\tiny \tt{(14)}} & \tt{78} & {\tiny \tt{(1037)}} & \tt{96} & {\tiny \tt{(9)}} & \tt{\color{myblue}{100}} & {\tiny \tt{(1)}} & \tt{99} & {\tiny \tt{(6)}} \\
 & \tt{small metal cube} & \tt{81} & {\tiny \tt{(12)}} & \tt{89} & {\tiny \tt{(13)}} & \tt{72} & {\tiny \tt{(2052)}} & \tt{59} & {\tiny \tt{(2)}} & \tt{\color{myblue}{99}} & {\tiny \tt{(7)}} \\
 & \tt{cube $\neg$small} & \tt{90} & {\tiny \tt{(9)}} & \tt{93} & {\tiny \tt{(12)}} & \tt{84} & {\tiny \tt{(1030)}} & \tt{60} & {\tiny \tt{(4)}} & \tt{\color{myblue}{99}} & {\tiny \tt{(5)}} \\
 & \tt{left of cube} & \tt{\color{myblue}{91}} & {\tiny \tt{(2060)}} & \tt{85} & {\tiny \tt{(3078)}} & \tt{60} & {\tiny \tt{(4096)}} & \tt{51} & {\tiny \tt{(1)}} & \tt{90} & {\tiny \tt{(9)}} \\
\midrule
\tt{cube\_region} & \tt{cube} & \tt{66} & {\tiny \tt{(7)}} & \tt{61} & {\tiny \tt{(10)}} & \tt{51} & {\tiny \tt{(1030)}} & \tt{\color{myblue}{99}} & {\tiny \tt{(1)}} & \tt{81} & {\tiny \tt{(7)}} \\
 & \tt{small cube} & \tt{69} & {\tiny \tt{(12)}} & \tt{73} & {\tiny \tt{(10)}} & \tt{61} & {\tiny \tt{(11)}} & \tt{60} & {\tiny \tt{(6)}} & \tt{\color{myblue}{91}} & {\tiny \tt{(7)}} \\
 & \tt{cube $\neg$red} & \tt{71} & {\tiny \tt{(12)}} & \tt{63} & {\tiny \tt{(15)}} & \tt{53} & {\tiny \tt{(1033)}} & \tt{79} & {\tiny \tt{(4)}} & \tt{\color{myblue}{96}} & {\tiny \tt{(7)}} \\
 & \tt{left of cube} & \tt{70} & {\tiny \tt{(4096)}} & \tt{53} & {\tiny \tt{(3078)}} & \tt{46} & {\tiny \tt{(4096)}} & \tt{32} & {\tiny \tt{(3076)}} & \tt{\color{myblue}{71}} & {\tiny \tt{(10)}} \\
\midrule
\tt{cube\_red} & \tt{cube} & \tt{77} & {\tiny \tt{(13)}} & \tt{77} & {\tiny \tt{(2055)}} & \tt{31} & {\tiny \tt{(2053)}} & \tt{\color{myblue}{99}} & {\tiny \tt{(1)}} & \tt{60} & {\tiny \tt{(6)}} \\
 & \tt{red obj.} & \tt{80} & {\tiny \tt{(14)}} & \tt{78} & {\tiny \tt{(18)}} & \tt{96} & {\tiny \tt{(10)}} & \tt{\color{myblue}{100}} & {\tiny \tt{(1)}} & \tt{\color{myblue}{100}} & {\tiny \tt{(5)}} \\
 & \tt{small cube} & \tt{78} & {\tiny \tt{(14)}} & \tt{\color{myblue}{83}} & {\tiny \tt{(1035)}} & \tt{53} & {\tiny \tt{(1030)}} & \tt{55} & {\tiny \tt{(3)}} & \tt{72} & {\tiny \tt{(7)}} \\
 & \tt{cube $\neg$small} & \tt{88} & {\tiny \tt{(9)}} & \tt{89} & {\tiny \tt{(11)}} & \tt{78} & {\tiny \tt{(2052)}} & \tt{56} & {\tiny \tt{(4)}} & \tt{\color{myblue}{100}} & {\tiny \tt{(6)}} \\
 & \tt{left of cube} & \tt{\color{myblue}{92}} & {\tiny \tt{(3079)}} & \tt{84} & {\tiny \tt{(1041)}} & \tt{59} & {\tiny \tt{(4096)}} & \tt{50} & {\tiny \tt{(3)}} & \tt{89} & {\tiny \tt{(9)}} \\
\bottomrule
\end{tabular}

}
\end{table}

\begin{table}[h!]
\caption{
\footnotesize
\textbf{Complete results on downstream tasks for ablations.} 
}
\label{table:ablation_full}
\vspace{-0.5em}
\centering
\scalebox{0.6}
{
\begin{tabular}{ll
R{0.5cm}@{\hspace{0.05cm}}L{0.33cm}
R{1.2cm}@{\hspace{0.05cm}}L{0.33cm}
R{1.2cm}@{\hspace{0.05cm}}L{0.33cm}
R{1.2cm}@{\hspace{0.05cm}}L{0.33cm}
}
\toprule
\multicolumn{1}{l}{\tt{Dataset}} & \multicolumn{1}{l}{\tt{Task}} & \multicolumn{2}{c}{\makebox[1.15cm]{\tt{\color{myblue}{\methodname}}}} & \multicolumn{2}{c}{\makebox[2.5cm]{\tt{w/o MI}}} & \multicolumn{2}{c}{\makebox[2.5cm]{\tt{w/o sparsity}}} & \multicolumn{2}{c}{\makebox[2.5cm]{\tt{w/o MI, sparsity}}} \\
\midrule
\tt{sphere\_metal} & \tt{sphere} & \tt{\color{myblue}{98}} & {\tiny \tt{(5)}} & \tt{98} & {\tiny \tt{(32)}} & \tt{97} & {\tiny \tt{(917)}} & \tt{88} & {\tiny \tt{(1548)}} \\
 & \tt{metal obj.} & \tt{\color{myblue}{98}} & {\tiny \tt{(6)}} & \tt{97} & {\tiny \tt{(88)}} & \tt{\color{myblue}{99}} & {\tiny \tt{(1780)}} & \tt{94} & {\tiny \tt{(3094)}} \\
 & \tt{small sphere} & \tt{\color{myblue}{99}} & {\tiny \tt{(6)}} & \tt{98} & {\tiny \tt{(33)}} & \tt{98} & {\tiny \tt{(513)}} & \tt{96} & {\tiny \tt{(1527)}} \\
 & \tt{sphere $\neg$red} & \tt{\color{myblue}{99}} & {\tiny \tt{(6)}} & \tt{98} & {\tiny \tt{(33)}} & \tt{96} & {\tiny \tt{(918)}} & \tt{88} & {\tiny \tt{(2331)}} \\
 & \tt{left of sphere} & \tt{90} & {\tiny \tt{(9)}} & \tt{90} & {\tiny \tt{(65)}} & \tt{\color{myblue}{92}} & {\tiny \tt{(423)}} & \tt{89} & {\tiny \tt{(2294)}} \\
\midrule
\tt{cyl\_small} & \tt{cyl} & \tt{\color{myblue}{98}} & {\tiny \tt{(5)}} & \tt{96} & {\tiny \tt{(34)}} & \tt{96} & {\tiny \tt{(920)}} & \tt{90} & {\tiny \tt{(2330)}} \\
 & \tt{small obj.} & \tt{\color{myblue}{98}} & {\tiny \tt{(6)}} & \tt{97} & {\tiny \tt{(88)}} & \tt{\color{myblue}{99}} & {\tiny \tt{(969)}} & \tt{95} & {\tiny \tt{(3094)}} \\
 & \tt{metal cyl} & \tt{\color{myblue}{99}} & {\tiny \tt{(6)}} & \tt{\color{myblue}{98}} & {\tiny \tt{(62)}} & \tt{\color{myblue}{99}} & {\tiny \tt{(1372)}} & \tt{96} & {\tiny \tt{(1528)}} \\
 & \tt{cyl $\neg$blue} & \tt{\color{myblue}{98}} & {\tiny \tt{(7)}} & \tt{97} & {\tiny \tt{(63)}} & \tt{97} & {\tiny \tt{(515)}} & \tt{90} & {\tiny \tt{(3094)}} \\
 & \tt{left of cyl} & \tt{89} & {\tiny \tt{(10)}} & \tt{90} & {\tiny \tt{(89)}} & \tt{\color{myblue}{91}} & {\tiny \tt{(18)}} & \tt{88} & {\tiny \tt{(3094)}} \\
\midrule
\tt{red\_cube} & \tt{red obj.} & \tt{\color{myblue}{99}} & {\tiny \tt{(4)}} & \tt{\color{myblue}{99}} & {\tiny \tt{(3)}} & \tt{99} & {\tiny \tt{(8)}} & \tt{97} & {\tiny \tt{(779)}} \\
 & \tt{cube} & \tt{97} & {\tiny \tt{(4)}} & \tt{96} & {\tiny \tt{(88)}} & \tt{\color{myblue}{98}} & {\tiny \tt{(918)}} & \tt{94} & {\tiny \tt{(2293)}} \\
 & \tt{small red obj.} & \tt{\color{myblue}{99}} & {\tiny \tt{(5)}} & \tt{\color{myblue}{99}} & {\tiny \tt{(6)}} & \tt{\color{myblue}{99}} & {\tiny \tt{(9)}} & \tt{97} & {\tiny \tt{(778)}} \\
 & \tt{red obj. $\neg$x-bin 0} & \tt{\color{myblue}{98}} & {\tiny \tt{(5)}} & \tt{97} & {\tiny \tt{(88)}} & \tt{96} & {\tiny \tt{(1780)}} & \tt{94} & {\tiny \tt{(2292)}} \\
 & \tt{left of red} & \tt{91} & {\tiny \tt{(32)}} & \tt{90} & {\tiny \tt{(89)}} & \tt{\color{myblue}{93}} & {\tiny \tt{(1328)}} & \tt{90} & {\tiny \tt{(3094)}} \\
\midrule
\tt{blue\_large} & \tt{blue obj.} & \tt{\color{myblue}{99}} & {\tiny \tt{(3)}} & \tt{\color{myblue}{99}} & {\tiny \tt{(4)}} & \tt{\color{myblue}{99}} & {\tiny \tt{(6)}} & \tt{97} & {\tiny \tt{(779)}} \\
 & \tt{large obj.} & \tt{\color{myblue}{99}} & {\tiny \tt{(6)}} & \tt{98} & {\tiny \tt{(32)}} & \tt{\color{myblue}{99}} & {\tiny \tt{(1279)}} & \tt{96} & {\tiny \tt{(1528)}} \\
 & \tt{blue metal obj.} & \tt{\color{myblue}{99}} & {\tiny \tt{(5)}} & \tt{\color{myblue}{99}} & {\tiny \tt{(6)}} & \tt{98} & {\tiny \tt{(1780)}} & \tt{98} & {\tiny \tt{(777)}} \\
 & \tt{blue obj. $\neg$cube} & \tt{\color{myblue}{99}} & {\tiny \tt{(5)}} & \tt{\color{myblue}{99}} & {\tiny \tt{(6)}} & \tt{\color{myblue}{99}} & {\tiny \tt{(9)}} & \tt{98} & {\tiny \tt{(779)}} \\
 & \tt{left of blue} & \tt{91} & {\tiny \tt{(8)}} & \tt{91} & {\tiny \tt{(66)}} & \tt{\color{myblue}{93}} & {\tiny \tt{(1327)}} & \tt{91} & {\tiny \tt{(3094)}} \\
\midrule
\tt{small\_rubber} & \tt{small obj.} & \tt{\color{myblue}{98}} & {\tiny \tt{(6)}} & \tt{96} & {\tiny \tt{(88)}} & \tt{90} & {\tiny \tt{(1780)}} & \tt{90} & {\tiny \tt{(3094)}} \\
 & \tt{rubber obj.} & \tt{\color{myblue}{97}} & {\tiny \tt{(5)}} & \tt{93} & {\tiny \tt{(88)}} & \tt{\color{myblue}{97}} & {\tiny \tt{(1372)}} & \tt{77} & {\tiny \tt{(3094)}} \\
 & \tt{small cube} & \tt{\color{myblue}{97}} & {\tiny \tt{(6)}} & \tt{97} & {\tiny \tt{(63)}} & \tt{\color{myblue}{97}} & {\tiny \tt{(875)}} & \tt{95} & {\tiny \tt{(2330)}} \\
 & \tt{small obj. $\neg$green} & \tt{\color{myblue}{98}} & {\tiny \tt{(7)}} & \tt{94} & {\tiny \tt{(36)}} & \tt{95} & {\tiny \tt{(1377)}} & \tt{89} & {\tiny \tt{(3094)}} \\
 & \tt{left of small} & \tt{\color{myblue}{93}} & {\tiny \tt{(9)}} & \tt{92} & {\tiny \tt{(41)}} & \tt{\color{myblue}{93}} & {\tiny \tt{(421)}} & \tt{91} & {\tiny \tt{(1552)}} \\
\midrule
\tt{metal\_purple} & \tt{metal obj.} & \tt{\color{myblue}{98}} & {\tiny \tt{(5)}} & \tt{77} & {\tiny \tt{(88)}} & \tt{40} & {\tiny \tt{(1376)}} & \tt{40} & {\tiny \tt{(2292)}} \\
 & \tt{purple obj.} & \tt{\color{myblue}{99}} & {\tiny \tt{(6)}} & \tt{94} & {\tiny \tt{(88)}} & \tt{\color{myblue}{99}} & {\tiny \tt{(922)}} & \tt{85} & {\tiny \tt{(3094)}} \\
 & \tt{metal sphere} & \tt{\color{myblue}{99}} & {\tiny \tt{(7)}} & \tt{97} & {\tiny \tt{(33)}} & \tt{88} & {\tiny \tt{(967)}} & \tt{89} & {\tiny \tt{(1546)}} \\
 & \tt{metal obj. $\neg$sphere} & \tt{78} & {\tiny \tt{(7)}} & \tt{\color{myblue}{96}} & {\tiny \tt{(36)}} & \tt{84} & {\tiny \tt{(514)}} & \tt{44} & {\tiny \tt{(3094)}} \\
 & \tt{left of metal} & \tt{90} & {\tiny \tt{(8)}} & \tt{92} & {\tiny \tt{(41)}} & \tt{\color{myblue}{93}} & {\tiny \tt{(514)}} & \tt{89} & {\tiny \tt{(3094)}} \\
\midrule
\tt{cube\_left} & \tt{cube} & \tt{\color{myblue}{97}} & {\tiny \tt{(5)}} & \tt{81} & {\tiny \tt{(60)}} & \tt{90} & {\tiny \tt{(921)}} & \tt{63} & {\tiny \tt{(3094)}} \\
 & \tt{small cube} & \tt{\color{myblue}{97}} & {\tiny \tt{(6)}} & \tt{87} & {\tiny \tt{(88)}} & \tt{91} & {\tiny \tt{(824)}} & \tt{81} & {\tiny \tt{(3094)}} \\
 & \tt{cube $\neg$red} & \tt{\color{myblue}{97}} & {\tiny \tt{(6)}} & \tt{75} & {\tiny \tt{(88)}} & \tt{85} & {\tiny \tt{(1376)}} & \tt{66} & {\tiny \tt{(3094)}} \\
 & \tt{left of cube} & \tt{75} & {\tiny \tt{(29)}} & \tt{77} & {\tiny \tt{(12)}} & \tt{\color{myblue}{77}} & {\tiny \tt{(14)}} & \tt{75} & {\tiny \tt{(1530)}} \\
\midrule
\tt{green\_front} & \tt{green obj.} & \tt{\color{myblue}{99}} & {\tiny \tt{(4)}} & \tt{97} & {\tiny \tt{(33)}} & \tt{\color{myblue}{99}} & {\tiny \tt{(6)}} & \tt{95} & {\tiny \tt{(778)}} \\
 & \tt{small green obj.} & \tt{\color{myblue}{99}} & {\tiny \tt{(5)}} & \tt{98} & {\tiny \tt{(35)}} & \tt{\color{myblue}{99}} & {\tiny \tt{(417)}} & \tt{98} & {\tiny \tt{(7)}} \\
 & \tt{green obj. $\neg$cyl} & \tt{\color{myblue}{99}} & {\tiny \tt{(6)}} & \tt{\color{myblue}{99}} & {\tiny \tt{(7)}} & \tt{\color{myblue}{98}} & {\tiny \tt{(416)}} & \tt{98} & {\tiny \tt{(7)}} \\
 & \tt{left of green} & \tt{92} & {\tiny \tt{(9)}} & \tt{88} & {\tiny \tt{(66)}} & \tt{\color{myblue}{93}} & {\tiny \tt{(1326)}} & \tt{89} & {\tiny \tt{(3094)}} \\
\midrule
\tt{large\_cyl} & \tt{large obj.} & \tt{\color{myblue}{99}} & {\tiny \tt{(4)}} & \tt{98} & {\tiny \tt{(4)}} & \tt{90} & {\tiny \tt{(414)}} & \tt{87} & {\tiny \tt{(784)}} \\
 & \tt{cyl} & \tt{84} & {\tiny \tt{(6)}} & \tt{81} & {\tiny \tt{(34)}} & \tt{\color{myblue}{98}} & {\tiny \tt{(1780)}} & \tt{72} & {\tiny \tt{(3094)}} \\
 & \tt{large red obj.} & \tt{\color{myblue}{100}} & {\tiny \tt{(5)}} & \tt{\color{myblue}{99}} & {\tiny \tt{(5)}} & \tt{98} & {\tiny \tt{(1780)}} & \tt{98} & {\tiny \tt{(778)}} \\
 & \tt{large obj. $\neg$yellow} & \tt{\color{myblue}{99}} & {\tiny \tt{(7)}} & \tt{97} & {\tiny \tt{(34)}} & \tt{89} & {\tiny \tt{(417)}} & \tt{89} & {\tiny \tt{(786)}} \\
 & \tt{left of large} & \tt{90} & {\tiny \tt{(8)}} & \tt{90} & {\tiny \tt{(40)}} & \tt{\color{myblue}{93}} & {\tiny \tt{(1377)}} & \tt{89} & {\tiny \tt{(1532)}} \\
\midrule
\tt{yellow\_metal} & \tt{yellow obj.} & \tt{\color{myblue}{99}} & {\tiny \tt{(3)}} & \tt{\color{myblue}{99}} & {\tiny \tt{(4)}} & \tt{\color{myblue}{99}} & {\tiny \tt{(964)}} & \tt{98} & {\tiny \tt{(780)}} \\
 & \tt{metal obj.} & \tt{\color{myblue}{98}} & {\tiny \tt{(5)}} & \tt{97} & {\tiny \tt{(60)}} & \tt{\color{myblue}{99}} & {\tiny \tt{(922)}} & \tt{96} & {\tiny \tt{(3094)}} \\
 & \tt{small yellow obj.} & \tt{\color{myblue}{99}} & {\tiny \tt{(5)}} & \tt{\color{myblue}{99}} & {\tiny \tt{(6)}} & \tt{\color{myblue}{99}} & {\tiny \tt{(919)}} & \tt{98} & {\tiny \tt{(779)}} \\
 & \tt{yellow obj. $\neg$sphere} & \tt{\color{myblue}{99}} & {\tiny \tt{(5)}} & \tt{\color{myblue}{99}} & {\tiny \tt{(6)}} & \tt{\color{myblue}{99}} & {\tiny \tt{(7)}} & \tt{98} & {\tiny \tt{(779)}} \\
 & \tt{left of yellow} & \tt{92} & {\tiny \tt{(9)}} & \tt{91} & {\tiny \tt{(42)}} & \tt{\color{myblue}{94}} & {\tiny \tt{(1328)}} & \tt{91} & {\tiny \tt{(2297)}} \\
\midrule
\tt{multi2} & \tt{sphere} & \tt{78} & {\tiny \tt{(5)}} & \tt{\color{myblue}{92}} & {\tiny \tt{(34)}} & \tt{71} & {\tiny \tt{(915)}} & \tt{72} & {\tiny \tt{(1547)}} \\
 & \tt{large obj.} & \tt{\color{myblue}{99}} & {\tiny \tt{(4)}} & \tt{98} & {\tiny \tt{(6)}} & \tt{90} & {\tiny \tt{(1324)}} & \tt{79} & {\tiny \tt{(2292)}} \\
 & \tt{large sphere} & \tt{\color{myblue}{100}} & {\tiny \tt{(6)}} & \tt{\color{myblue}{99}} & {\tiny \tt{(6)}} & \tt{82} & {\tiny \tt{(915)}} & \tt{91} & {\tiny \tt{(780)}} \\
 & \tt{sphere $\neg$x-bin 0} & \tt{\color{myblue}{95}} & {\tiny \tt{(8)}} & \tt{80} & {\tiny \tt{(88)}} & \tt{57} & {\tiny \tt{(1780)}} & \tt{59} & {\tiny \tt{(2292)}} \\
 & \tt{left of sphere} & \tt{75} & {\tiny \tt{(9)}} & \tt{90} & {\tiny \tt{(66)}} & \tt{\color{myblue}{92}} & {\tiny \tt{(1780)}} & \tt{86} & {\tiny \tt{(3094)}} \\
\midrule
\tt{multi3} & \tt{cube} & \tt{62} & {\tiny \tt{(5)}} & \tt{\color{myblue}{68}} & {\tiny \tt{(62)}} & \tt{56} & {\tiny \tt{(1371)}} & \tt{45} & {\tiny \tt{(2292)}} \\
 & \tt{small obj.} & \tt{95} & {\tiny \tt{(5)}} & \tt{\color{myblue}{96}} & {\tiny \tt{(88)}} & \tt{90} & {\tiny \tt{(1325)}} & \tt{86} & {\tiny \tt{(3094)}} \\
 & \tt{small cube} & \tt{\color{myblue}{71}} & {\tiny \tt{(8)}} & \tt{\color{myblue}{71}} & {\tiny \tt{(36)}} & \tt{54} & {\tiny \tt{(1780)}} & \tt{62} & {\tiny \tt{(3094)}} \\
 & \tt{cube $\neg$small} & \tt{\color{myblue}{99}} & {\tiny \tt{(6)}} & \tt{\color{myblue}{99}} & {\tiny \tt{(6)}} & \tt{94} & {\tiny \tt{(413)}} & \tt{90} & {\tiny \tt{(780)}} \\
 & \tt{left of cube} & \tt{89} & {\tiny \tt{(8)}} & \tt{\color{myblue}{89}} & {\tiny \tt{(64)}} & \tt{\color{myblue}{90}} & {\tiny \tt{(873)}} & \tt{82} & {\tiny \tt{(3094)}} \\
\midrule
\tt{cube\_gray10k} & \tt{cube} & \tt{55} & {\tiny \tt{(6)}} & \tt{\color{myblue}{72}} & {\tiny \tt{(34)}} & \tt{33} & {\tiny \tt{(1780)}} & \tt{39} & {\tiny \tt{(3094)}} \\
 & \tt{gray obj.} & \tt{\color{myblue}{99}} & {\tiny \tt{(6)}} & \tt{96} & {\tiny \tt{(62)}} & \tt{\color{myblue}{99}} & {\tiny \tt{(917)}} & \tt{91} & {\tiny \tt{(3094)}} \\
 & \tt{small metal cube} & \tt{\color{myblue}{99}} & {\tiny \tt{(7)}} & \tt{89} & {\tiny \tt{(9)}} & \tt{91} & {\tiny \tt{(14)}} & \tt{96} & {\tiny \tt{(781)}} \\
 & \tt{cube $\neg$small} & \tt{\color{myblue}{99}} & {\tiny \tt{(5)}} & \tt{99} & {\tiny \tt{(6)}} & \tt{94} & {\tiny \tt{(464)}} & \tt{89} & {\tiny \tt{(780)}} \\
 & \tt{left of cube} & \tt{\color{myblue}{90}} & {\tiny \tt{(9)}} & \tt{89} & {\tiny \tt{(90)}} & \tt{\color{myblue}{91}} & {\tiny \tt{(426)}} & \tt{81} & {\tiny \tt{(3094)}} \\
\midrule
\tt{cube\_region} & \tt{cube} & \tt{\color{myblue}{81}} & {\tiny \tt{(7)}} & \tt{68} & {\tiny \tt{(34)}} & \tt{61} & {\tiny \tt{(1324)}} & \tt{44} & {\tiny \tt{(2324)}} \\
 & \tt{small cube} & \tt{\color{myblue}{91}} & {\tiny \tt{(7)}} & \tt{84} & {\tiny \tt{(11)}} & \tt{67} & {\tiny \tt{(1780)}} & \tt{69} & {\tiny \tt{(1546)}} \\
 & \tt{cube $\neg$red} & \tt{\color{myblue}{96}} & {\tiny \tt{(7)}} & \tt{85} & {\tiny \tt{(10)}} & \tt{68} & {\tiny \tt{(921)}} & \tt{60} & {\tiny \tt{(780)}} \\
 & \tt{left of cube} & \tt{\color{myblue}{71}} & {\tiny \tt{(10)}} & \tt{52} & {\tiny \tt{(90)}} & \tt{54} & {\tiny \tt{(1780)}} & \tt{50} & {\tiny \tt{(3094)}} \\
\midrule
\tt{cube\_red} & \tt{cube} & \tt{60} & {\tiny \tt{(6)}} & \tt{\color{myblue}{69}} & {\tiny \tt{(5)}} & \tt{52} & {\tiny \tt{(870)}} & \tt{51} & {\tiny \tt{(1526)}} \\
 & \tt{red obj.} & \tt{\color{myblue}{100}} & {\tiny \tt{(5)}} & \tt{90} & {\tiny \tt{(62)}} & \tt{\color{myblue}{99}} & {\tiny \tt{(916)}} & \tt{92} & {\tiny \tt{(2292)}} \\
 & \tt{small cube} & \tt{72} & {\tiny \tt{(7)}} & \tt{68} & {\tiny \tt{(7)}} & \tt{54} & {\tiny \tt{(1780)}} & \tt{\color{myblue}{84}} & {\tiny \tt{(1528)}} \\
 & \tt{cube $\neg$small} & \tt{\color{myblue}{100}} & {\tiny \tt{(6)}} & \tt{99} & {\tiny \tt{(7)}} & \tt{96} & {\tiny \tt{(8)}} & \tt{89} & {\tiny \tt{(780)}} \\
 & \tt{left of cube} & \tt{89} & {\tiny \tt{(9)}} & \tt{90} & {\tiny \tt{(90)}} & \tt{\color{myblue}{90}} & {\tiny \tt{(424)}} & \tt{83} & {\tiny \tt{(3094)}} \\
\bottomrule
\end{tabular}

}

\end{table}

\begin{table}[h!]
\caption{
\footnotesize
\textbf{Complete results on downstream tasks without sparsity-aware learning rule.} 
}
\label{table:learningrule_full}

\vspace{-0.5em}
\centering
\scalebox{0.6}
{
\begin{tabular}{ll *{5}{c}}
\toprule
\multicolumn{1}{l}{\tt{Dataset}} & \multicolumn{1}{l}{\tt{Task}} & \makebox[1.15cm]{\tt{Vanilla}} & \makebox[1.15cm]{\tt{$\beta$-VAE}} & \makebox[1.15cm]{\tt{TC-VAE}} & \makebox[1.15cm]{\tt{PACS}} & \makebox[1.15cm]{\tt{\color{myblue}{\methodname}}} \\
\midrule
\tt{sphere\_metal} & \tt{sphere} & \tt{94} & \tt{87} & \tt{70} & \tt{\color{myblue}{100}} & \tt{78} \\
 & \tt{metal obj.} & \tt{99} & \tt{99} & \tt{95} & \tt{\color{myblue}{100}} & \tt{99} \\
 & \tt{small sphere} & \tt{\color{myblue}{98}} & \tt{94} & \tt{86} & \tt{63} & \tt{88} \\
 & \tt{sphere $\neg$red} & \tt{\color{myblue}{95}} & \tt{88} & \tt{74} & \tt{78} & \tt{82} \\
 & \tt{left of sphere} & \tt{\color{myblue}{94}} & \tt{89} & \tt{81} & \tt{48} & \tt{86} \\
\midrule
\tt{cyl\_small} & \tt{cyl} & \tt{97} & \tt{91} & \tt{65} & \tt{\color{myblue}{99}} & \tt{89} \\
 & \tt{small obj.} & \tt{99} & \tt{99} & \tt{92} & \tt{\color{myblue}{100}} & \tt{99} \\
 & \tt{metal cyl} & \tt{\color{myblue}{99}} & \tt{98} & \tt{83} & \tt{58} & \tt{97} \\
 & \tt{cyl $\neg$blue} & \tt{\color{myblue}{98}} & \tt{93} & \tt{68} & \tt{78} & \tt{90} \\
 & \tt{left of cyl} & \tt{\color{myblue}{95}} & \tt{88} & \tt{77} & \tt{45} & \tt{89} \\
\midrule
\tt{red\_cube} & \tt{red obj.} & \tt{98} & \tt{99} & \tt{93} & \tt{\color{myblue}{100}} & \tt{97} \\
 & \tt{cube} & \tt{98} & \tt{98} & \tt{94} & \tt{\color{myblue}{99}} & \tt{97} \\
 & \tt{small red obj.} & \tt{\color{myblue}{99}} & \tt{99} & \tt{95} & \tt{77} & \tt{\color{myblue}{99}} \\
 & \tt{red obj. $\neg$x-bin 0} & \tt{96} & \tt{\color{myblue}{97}} & \tt{92} & \tt{90} & \tt{92} \\
 & \tt{left of red} & \tt{\color{myblue}{95}} & \tt{90} & \tt{84} & \tt{59} & \tt{91} \\
\midrule
\tt{blue\_large} & \tt{blue obj.} & \tt{98} & \tt{99} & \tt{96} & \tt{\color{myblue}{100}} & \tt{97} \\
 & \tt{large obj.} & \tt{\color{myblue}{100}} & \tt{99} & \tt{97} & \tt{\color{myblue}{100}} & \tt{99} \\
 & \tt{blue metal obj.} & \tt{\color{myblue}{99}} & \tt{\color{myblue}{99}} & \tt{97} & \tt{77} & \tt{99} \\
 & \tt{blue obj. $\neg$cube} & \tt{\color{myblue}{99}} & \tt{\color{myblue}{99}} & \tt{95} & \tt{79} & \tt{98} \\
 & \tt{left of blue} & \tt{\color{myblue}{96}} & \tt{90} & \tt{87} & \tt{59} & \tt{90} \\
\midrule
\tt{small\_rubber} & \tt{small obj.} & \tt{95} & \tt{88} & \tt{76} & \tt{\color{myblue}{100}} & \tt{93} \\
 & \tt{rubber obj.} & \tt{94} & \tt{91} & \tt{88} & \tt{\color{myblue}{99}} & \tt{98} \\
 & \tt{small cube} & \tt{\color{myblue}{98}} & \tt{96} & \tt{88} & \tt{58} & \tt{95} \\
 & \tt{small obj. $\neg$green} & \tt{\color{myblue}{95}} & \tt{88} & \tt{71} & \tt{76} & \tt{94} \\
 & \tt{left of small} & \tt{\color{myblue}{96}} & \tt{91} & \tt{89} & \tt{62} & \tt{90} \\
\midrule
\tt{metal\_purple} & \tt{metal obj.} & \tt{68} & \tt{59} & \tt{25} & \tt{\color{myblue}{81}} & \tt{14} \\
 & \tt{purple obj.} & \tt{66} & \tt{54} & \tt{71} & \tt{\color{myblue}{99}} & \tt{88} \\
 & \tt{metal sphere} & \tt{\color{myblue}{95}} & \tt{81} & \tt{75} & \tt{59} & \tt{90} \\
 & \tt{metal obj. $\neg$sphere} & \tt{\color{myblue}{80}} & \tt{74} & \tt{47} & \tt{47} & \tt{34} \\
 & \tt{left of metal} & \tt{\color{myblue}{94}} & \tt{90} & \tt{82} & \tt{51} & \tt{76} \\
\midrule
\tt{cube\_left} & \tt{cube} & \tt{81} & \tt{84} & \tt{69} & \tt{\color{myblue}{99}} & \tt{89} \\
 & \tt{small cube} & \tt{92} & \tt{92} & \tt{80} & \tt{59} & \tt{\color{myblue}{94}} \\
 & \tt{cube $\neg$red} & \tt{84} & \tt{84} & \tt{72} & \tt{77} & \tt{\color{myblue}{91}} \\
 & \tt{left of cube} & \tt{77} & \tt{72} & \tt{70} & \tt{51} & \tt{\color{myblue}{79}} \\
\midrule
\tt{green\_front} & \tt{green obj.} & \tt{96} & \tt{98} & \tt{96} & \tt{\color{myblue}{100}} & \tt{98} \\
 & \tt{small green obj.} & \tt{\color{myblue}{99}} & \tt{\color{myblue}{99}} & \tt{98} & \tt{77} & \tt{\color{myblue}{99}} \\
 & \tt{green obj. $\neg$cyl} & \tt{\color{myblue}{98}} & \tt{\color{myblue}{98}} & \tt{97} & \tt{78} & \tt{\color{myblue}{99}} \\
 & \tt{left of green} & \tt{\color{myblue}{95}} & \tt{89} & \tt{87} & \tt{58} & \tt{90} \\
\midrule
\tt{large\_cyl} & \tt{large obj.} & \tt{97} & \tt{80} & \tt{78} & \tt{\color{myblue}{100}} & \tt{38} \\
 & \tt{cyl} & \tt{92} & \tt{66} & \tt{74} & \tt{\color{myblue}{99}} & \tt{92} \\
 & \tt{large red obj.} & \tt{\color{myblue}{99}} & \tt{95} & \tt{95} & \tt{76} & \tt{\color{myblue}{99}} \\
 & \tt{large obj. $\neg$yellow} & \tt{\color{myblue}{98}} & \tt{81} & \tt{83} & \tt{75} & \tt{45} \\
 & \tt{left of large} & \tt{\color{myblue}{95}} & \tt{89} & \tt{88} & \tt{65} & \tt{76} \\
\midrule
\tt{yellow\_metal} & \tt{yellow obj.} & \tt{99} & \tt{99} & \tt{98} & \tt{\color{myblue}{100}} & \tt{98} \\
 & \tt{metal obj.} & \tt{99} & \tt{\color{myblue}{100}} & \tt{96} & \tt{\color{myblue}{100}} & \tt{99} \\
 & \tt{small yellow obj.} & \tt{\color{myblue}{99}} & \tt{\color{myblue}{99}} & \tt{98} & \tt{75} & \tt{99} \\
 & \tt{yellow obj. $\neg$sphere} & \tt{\color{myblue}{99}} & \tt{\color{myblue}{99}} & \tt{98} & \tt{77} & \tt{98} \\
 & \tt{left of yellow} & \tt{\color{myblue}{96}} & \tt{91} & \tt{89} & \tt{58} & \tt{91} \\
\midrule
\tt{multi2} & \tt{sphere} & \tt{81} & \tt{53} & \tt{41} & \tt{\color{myblue}{91}} & \tt{44} \\
 & \tt{large obj.} & \tt{99} & \tt{86} & \tt{76} & \tt{\color{myblue}{100}} & \tt{65} \\
 & \tt{large sphere} & \tt{\color{myblue}{96}} & \tt{84} & \tt{69} & \tt{58} & \tt{59} \\
 & \tt{sphere $\neg$x-bin 0} & \tt{\color{myblue}{84}} & \tt{53} & \tt{36} & \tt{67} & \tt{52} \\
 & \tt{left of sphere} & \tt{\color{myblue}{93}} & \tt{86} & \tt{64} & \tt{42} & \tt{76} \\
\midrule
\tt{multi3} & \tt{cube} & \tt{59} & \tt{74} & \tt{34} & \tt{\color{myblue}{92}} & \tt{51} \\
 & \tt{small obj.} & \tt{95} & \tt{92} & \tt{65} & \tt{\color{myblue}{100}} & \tt{87} \\
 & \tt{small cube} & \tt{70} & \tt{\color{myblue}{78}} & \tt{49} & \tt{57} & \tt{69} \\
 & \tt{cube $\neg$small} & \tt{\color{myblue}{94}} & \tt{92} & \tt{75} & \tt{61} & \tt{80} \\
 & \tt{left of cube} & \tt{\color{myblue}{91}} & \tt{84} & \tt{64} & \tt{44} & \tt{81} \\
\midrule
\tt{cube\_gray10k} & \tt{cube} & \tt{60} & \tt{68} & \tt{27} & \tt{\color{myblue}{90}} & \tt{47} \\
 & \tt{gray obj.} & \tt{87} & \tt{77} & \tt{91} & \tt{\color{myblue}{100}} & \tt{98} \\
 & \tt{small metal cube} & \tt{88} & \tt{86} & \tt{67} & \tt{59} & \tt{\color{myblue}{95}} \\
 & \tt{cube $\neg$small} & \tt{\color{myblue}{96}} & \tt{91} & \tt{71} & \tt{61} & \tt{90} \\
 & \tt{left of cube} & \tt{\color{myblue}{92}} & \tt{84} & \tt{60} & \tt{46} & \tt{85} \\
\midrule
\tt{cube\_region} & \tt{cube} & \tt{58} & \tt{78} & \tt{52} & \tt{\color{myblue}{95}} & \tt{69} \\
 & \tt{small cube} & \tt{65} & \tt{80} & \tt{64} & \tt{59} & \tt{\color{myblue}{85}} \\
 & \tt{cube $\neg$red} & \tt{60} & \tt{74} & \tt{55} & \tt{\color{myblue}{75}} & \tt{75} \\
 & \tt{left of cube} & \tt{\color{myblue}{70}} & \tt{54} & \tt{46} & \tt{33} & \tt{64} \\
\midrule
\tt{cube\_red} & \tt{cube} & \tt{55} & \tt{64} & \tt{28} & \tt{\color{myblue}{83}} & \tt{51} \\
 & \tt{red obj.} & \tt{88} & \tt{87} & \tt{93} & \tt{\color{myblue}{100}} & \tt{99} \\
 & \tt{small cube} & \tt{74} & \tt{73} & \tt{45} & \tt{57} & \tt{\color{myblue}{80}} \\
 & \tt{cube $\neg$small} & \tt{\color{myblue}{95}} & \tt{89} & \tt{67} & \tt{61} & \tt{84} \\
 & \tt{left of cube} & \tt{\color{myblue}{92}} & \tt{85} & \tt{59} & \tt{43} & \tt{80} \\
\bottomrule
\end{tabular}

}
\end{table}

\clearpage
\numberwithin{theorem}{section}
\numberwithin{lemma}{section}
\numberwithin{definition}{section}

\section{Proofs}
\label{sec:proof}
Here, we prove the main theorems of the paper.
Throughout the proof, we consider a binary representation $z \in \{0,1 \}^d$. For the proof, we define few definitions. For $j \in [d]$ write $z \oplus e_j$ for $z$ with coordinate $j$ flipped, and for $S \subseteq [d]$ write $z_S \in \{0,1\}^{|S|}$ for the restriction of $z$ to the coordinates in $S$. 

We define a \textit{variable support} of a function, which indicates the index of the subset that the function is dependent on:

\vspace{0.5em}
\begin{definition}[Variable support of a function]
For $f : \{0,1\}^d \to \mathbb{R}$,
\[
\vsupp(f) \;=\; \bigl\{\, j \in [d] \;:\; \exists\, z \in \{0,1\}^d
\text{ with } f(z) \neq f(z \oplus e_j) \,\bigr\}.
\]
\end{definition}

The variable support coincides with the sparsity of a function on the full hypercube (\Cref{lem:minsupport} below), but the two can differ when the representation does not realize every pattern. For example, if $z = (w_1, w_2, w_1 \land w_2)$, the task $f = z_1 + z_2$ is $2$-sparse, but on the realized patterns it can equally be written as $(z_1 \lor z_2) + z_3$, whose variable support is $\{1,2,3\}$: on a redundant support the variable support depends on the chosen representation of the task. Full support of the representation (\Cref{assumption:sparse}) removes this ambiguity.

\vspace{0.5em}
\begin{lemma}[Variable support is a minimal support]
\label{lem:minsupport}
Let $f : \{0,1\}^d \to \mathbb{R}$. Then $f$ is a function of $z_A$
if and only if $A \supseteq \vsupp f$. Consequently the minimal such
$A$ is unique and equals $\vsupp f$.
\end{lemma}
 
\begin{proof}
($\Leftarrow$) Let $A \supseteq \vsupp f$ and let $z'$ agree with $z$ in $A$ (i.e., $z_A = z'_A$). Let $j_1, \dots, j_r$ be the coordinates on which $z$ and $z'$ differ; all lie outside $A$, hence outside $\vsupp f$, so $f(u) = f(u \oplus e_{j_t})$ for \emph{every} $u$ and every $t$. Flipping $j_1, \dots, j_r$ in turn yields a path $z = z^{(0)}, z^{(1)}, \dots, z^{(r)} = z'$ along which $f$ is constant, leading to $f(z) = f(z')$. Thus $f$ is a function of $z_A$. 

($\Rightarrow$) If $f(z) = g(z_A)$ and $j
\notin A$, then $f(z) = f(z \oplus e_j)$ for all $z$, implying $j \notin \vsupp(f)$. Therefore, $\vsupp(f) \subseteq A$.
\end{proof}

With the variable support and \Cref{lem:minsupport} in hand, we now formally define \emph{task sparsity} under a representation $\phi$.

\vspace{0.5em}
\begin{definition}[Sparsity of a task under a representation]
\label{definition:sparsity} 
Let $T$ be a task with labels $y = f_T(z^\star)$, $z^\star = \phi^\star(x)$, and let $z = \phi(x) \in \{0,1\}^d$ be a representation that is sufficient for $T$, i.e., some head $g : \{0,1\}^d \to \mathbb{R}$ satisfies $g(\phi(x)) = f_T(\phi^\star(x))$ for all $x$. The \emph{sparsity of $T$ under $\phi$} is the smallest number of coordinates of $z$ that such a head must use:
\[
s_\phi(T) := \min\bigl\{ |\vsupp g| \;:\; g \circ \phi = f_T \circ \phi^\star \bigr\}.
\]
Under the ground-truth representation, $s_{\phi^\star}(T) = |\vsupp f_T|$, the number of latent factors the task depends on.
\end{definition}
 
The sparsity of a task depends on the representation. For instance, the task $f_T = z^\star_1 \oplus z^\star_2$ has $s_{\phi^\star}(T) = 2$, but under the representation $z = (z^\star_1,\, z^\star_1 \oplus z^\star_2,\, z^\star_3)$ the head $g(z) = z_2$ computes it, so $s_\phi(T) = 1$; conversely, the task $z^\star_2 = z_1 \oplus z_2$ becomes denser under this representation. \Cref{thm:population_identifiability} asserts that, for suitable task distributions, the average $\mathcal{L}(\phi)$ is nonetheless minimized only by representations equivalent to $\phi^\star$.
 
\clearpage
\subsection{Proof of \Cref{thm:impossibility}}
\label{sec:proof_impossibility}

We prove \Cref{thm:impossibility} by explicitly constructing, for any $k$-sparse $f$, a labeled subspace $U$ that satisfies \Cref{assumption:identifiability,assumption:sparse}, together with a task $f'$ that is not distinguishable from $f$ on $U$.

\vspace{0.5em}
\begin{theorem}[Impossibility without task structure]
\label{thm:impossibility-min}
Let $k < d$ and let $f$ be a $k$-sparse task with $\vsupp f = S$, $|S| = k$, w.l.o.g.\ $S = [k]$. Suppose every pattern of $z^\star_{[d] \setminus \{k+1\}}$ is realized on the slice $\{z^\star_{k+1} = 0\}$ and $p(z^\star_{k+1} = 1) > 0$ (both
implied by full support). Set
\[
U := \{x \in X : z^\star_{k+1}(x) = 0\}, \qquad
f'(z) := f(z) + z_{k+1}.
\]
Then:
\begin{enumerate}[label=(\alph*)]
\item \textbf{(Sparse identifiability holds.)} The pair $(f, U)$
satisfies Assumption~\ref{assumption:identifiability}: any $k$-sparse predictor agreeing with $f$ on $U$ equals $f$ on $\mathcal{Z}$. 
\item \textbf{(Unrestricted learning fails.)} $f' = f$ on $U$; $f' \neq f$ exactly on $\{z^\star_{k+1} = 1\}$, an event of positive probability; and $\vsupp f' = S \cup \{k+1\}$, so $f'$ is not $k$-sparse. 
\item Consequently, labeled samples from $U$ have the same distribution under $f$ and $f'$, so no predictor chosen from the unrestricted class of all functions on the basis of labeled samples in $U$ can determine $f$ on $X$.
\end{enumerate}
\end{theorem}

\begin{proof}
(a) Let $g$ be $k$-sparse with $g = f$ on $U$, and set $\delta := g - f$. Since every pattern of the remaining coordinates is realized on the slice, $\delta$ vanishes identically on $\{z : z_{k+1} = 0\}$ as a function. Suppose $g \neq f$, and pick $w \in \mathcal{Z}$ with $g(w) \neq f(w)$; necessarily $w_{k+1} = 1$. Then
\[
g(w \oplus e_{k+1}) = f(w \oplus e_{k+1}) = f(w) \neq g(w),
\]
hence $k+1 \in \vsupp g$. Moreover, every $i \in S$ remains in $\vsupp g$, as $g=f$ on $U$ and $\supp f = S$. Therefore $|\vsupp g| \ge |S| + 1 = k + 1$, contradicting by \Cref{lem:minsupport} that $g$ is $k$-sparse. Therefore, $g = f$.
 
(b) Agreement on $U$ and disagreement on $\{z^\star_{k+1} = 1\}$ are immediate from the definition, since $z_{k+1} \equiv 0$ on $U$. Flipping coordinate $k+1$ changes $f'$ by $\pm 1$ at every point, and flipping $i \in S$ at a point of the slice changes $f'$ exactly as it changes $f$; hence $\vsupp f' = S \cup \{k+1\}$, and $f'$ depends on $k+1$ variables, so $f'$ is not $k$-sparse by \Cref{lem:minsupport}.

(c) By (a), the labels $y = f(z^\star(x))$ and $y' = f'(z^\star(x))$ coincide for every $x \in U$, so the learning rule receives identical data for two tasks and outputs the same predictor. By (b), that predictor fails to predict on at least one of the two tasks.
\end{proof}


\subsection{Proof of \Cref{thm:possibility}}
\label{sec:proof_possibility}

The proof of \Cref{thm:possibility} is immediate from \Cref{assumption:identifiability}. 
 
\begin{theorem}[OOD generalization under Sparse Representations]
Let $z^\star=\phi^\star(x)$ denote the latent representation satisfying
Assumption~\ref{assumption:sparse}. Suppose the downstream task is
generated as
\[
y=f(z^\star),
\]
where $f$ is $k$-sparse and $x$ is sampled from subspace $U$ following \Cref{assumption:identifiability}.
 
Then the learning rule that finds the minimal variable support among the predictors consistent with the labeled samples in $U$, i.e.,
\[
\hat f \in \argmin_{\hat f} |\vsupp \hat f| \quad \text{s.t.} ~y=\hat f(\phi^\star(x))~~\forall x \in U,
\] 
uniquely recovers $f$ and therefore generalizes to the full distribution $P_X$.
\end{theorem}
 
\begin{proof}
Since $y = f(\phi^\star(x))$ for all $x$, the ground-truth $f$ satisfies the constraint of the program, so any minimizer $\hat f$ has $|\vsupp \hat f| \le |\vsupp f|$, and $\hat f$ agrees with $f$ on $U$ by feasibility. By \Cref{assumption:identifiability}, $|\vsupp \hat f| \ge |\vsupp f|$, so equality holds and $\hat f = f$ on $\mathcal{Z}$. Since $y = f(z^\star(x))$ for every $x$, $\hat f$ has zero risk under $P_X$.
\end{proof}

\clearpage
\subsection{Proof of \Cref{thm:population_identifiability}}
\label{sec:proof_population_identifiability}

\subsubsection{Formalizing the richness of task distribution}

Here, we formalize the ``sufficiently rich'' task distribution of the multi-task dataset used in \Cref{thm:population_identifiability}.
Each task $T \sim \mathcal{D}_{\mathcal T}$ consists of a support $S_T \subseteq [d]$ and a function $f_T : \mathcal{Z} \to \mathcal{Y}$ of the form $f_T(z^\star) = \tilde f_T(z^\star_{S_T})$, where $\mathcal{Y} \subset \mathbb{R}$ is a finite answer set (e.g., $\{0,1\}$ for yes/no questions, $n$ discrete bins for counting questions with maximum $n$ objects), with labels $y = f_T(\phi^\star(x))$. 

\begin{assumption}[Joint distinguishability with a common anchor]
\label{ass:common_anchor_tasks}
Fix an integer $k$ with $1 \le k < d$, and let
$\mathcal Z=\{0,1\}^d$.
Each task $T\sim\mathcal D_{\mathcal T}$ consists of a support
$S_T\subseteq[d]$ and a function
$f_T(u)=\widetilde f_T(u_{S_T})$, where
$\widetilde f_T:\{0,1\}^{S_T}\to\mathcal Y$.
The task distribution satisfies the following conditions:
\normalfont
\begin{enumerate}
\item $|S_T|=k$ almost surely, and
\begin{align}
\Pr(S_T=S)>0
\qquad\text{for every }S\subseteq[d]\text{ with }|S|=k.
\end{align}
\item For every $S$ and every pair of distinct inputs
$a,b\in\{0,1\}^{S}$,
\begin{align}
\Pr\!\left(
\widetilde f_T(a)\ne\widetilde f_T(b)
\mid S_T=S
\right)>0.
\end{align}
\item For every $S$, there exists an \emph{anchor}
$a_S\in\{0,1\}^{S}$ such that
\begin{align}
\Pr\!\left(
\widetilde f_T^{-1}\!\left(\widetilde f_T(a_S)\right)
=\{a_S\}
\mid S_T=S
\right)=1.
\end{align}
\end{enumerate}
\end{assumption}

Joint distinguishability requires the task family to collaboratively distinguish all distinct inputs (different tasks can distinguish different pairs). We additionally require an \emph{anchor} that every task on that support can recognize uniquely. 

\textbf{Disclaimer.} The auxiliary CLEVR programs used in \Cref{sec:experiments} are structured tasks and therefore do \emph{not} generally satisfy this joint distinguishability condition. We do not claim that \Cref{thm:population_identifiability} theoretically supports the result of our experiments; \Cref{thm:population_identifiability} should be viewed as a sufficient-condition for the identifiability rather than as a formal characterization of our CLEVR task bank. The experiments test whether the same task sparsity principle is effective outside these idealized conditions.

\begin{lemma}[Sufficient representations are bijective recoding of $\phi^\star$]
\label{lem:sufficient_bijective_recoding}
Let $\mathcal Z=\{0,1\}^d$ and let
$\phi^\star:\mathcal X\to\mathcal Z$ be surjective.
Suppose a distribution over task functions
$f_T:\mathcal Z\to\mathcal Y$ satisfies
\begin{equation}
\Pr_T\bigl(f_T(u)\ne f_T(u')\bigr)>0
\qquad\text{for every distinct }u,u'\in\mathcal Z.
\label{eq:bijective_recoding_separation}
\end{equation}
Let $\phi:\mathcal X\to\mathcal Z$ be sufficient for almost every
task: for almost every $T$, there exists a head
$g_T:\mathcal Z\to\mathcal Y$ such that
\begin{align}
g_T(\phi(x))=f_T(\phi^\star(x))
\qquad\text{for every }x\in\mathcal X.
\end{align}
Then $\phi$ is surjective, and there exists a unique bijection
$h:\mathcal Z\to\mathcal Z$ such that
\begin{align}
\phi=h\circ\phi^\star.
\end{align}
Moreover, every task has a unique exact head on the learned cube,
given by $g_T=f_T\circ h^{-1}$.
Conversely, every bijective recoding of $\phi^\star$ is sufficient
for every task.
\end{lemma}

\begin{proof}
Suppose $\phi(x)=\phi(x')$ but
$u:=\phi^\star(x)\ne\phi^\star(x')=:u'$.
By \Cref{eq:bijective_recoding_separation}, the event
$f_T(u)\ne f_T(u')$ has positive probability and therefore
contains a task for which exact prediction holds.
For this task,
\begin{align}
f_T(u)=g_T(\phi(x))=g_T(\phi(x'))=f_T(u'),
\end{align}
a contradiction.
Thus the decoder
\begin{align}
v:\phi(\mathcal X)\to\mathcal Z,
\qquad v(\phi(x)):=\phi^\star(x),
\end{align}
is well-defined.
Surjectivity of $\phi^\star$ makes $v$ surjective.
Since $\phi(\mathcal X)\subseteq\mathcal Z$ and
$|\mathcal Z|=2^d$, it follows that
$\phi(\mathcal X)=\mathcal Z$ and $v$ is bijective.
Setting $h=v^{-1}$ gives $\phi=h\circ\phi^\star$;
surjectivity of $\phi^\star$ ensures uniqueness of $h$.
For every task, the head $g_T=f_T\circ h^{-1}$ gives exact
prediction, and surjectivity of $\phi$ makes this head unique.
The same formula shows that any bijective recoding is sufficient
for every task.
\end{proof}

\begin{theorem}[Identification from average task sparsity]
\label{thm:common_anchor_identification}
Let $\phi^\star:\mathcal X\to\mathcal Z$ be surjective, and suppose Assumption~\ref{ass:common_anchor_tasks} holds.
Consider a sufficient representation $\phi:\mathcal X\to\mathcal Z$ which for every task $T$, there exists a head
\begin{align}
g_T(\phi(x))=f_T(\phi^\star(x))
\,\,\,\,\text{for every }x\in\mathcal X.
\end{align}
Define the sparsity objective under the representation $\phi$,
\begin{align}
s_\phi(T)
:=
\min_{g:\,g\circ\phi=f_T\circ\phi^\star}
\bigl|\operatorname{vsupp}(g)\bigr|,
\qquad
\mathcal L(\phi):=\mathbb E_T[s_\phi(T)].
\end{align}
Then $\mathcal L(\phi)\ge k$, with equality if and only if there exist a permutation $\sigma$ of $[d]$ and an invertible function $v_i: \{0,1\} \rightarrow \{0,1\}$ such that
\begin{align}
\phi_i(x)=v_i(\phi^\star_{\sigma(i)}(x))
\,\,\,
\text{for every }i\in[d]\text{ and }x\in\mathcal X.
\end{align}
\end{theorem}

\begin{proof}

\ul{($L(\phi) \geq k$).}
By \Cref{lem:sufficient_bijective_recoding}, we have bijection $h$ with $\phi=h^{-1}\circ\phi^\star$. The unique task heads and their sparsities are
\begin{align}
g_T(z)=\widetilde f_T\bigl(h(z)_{S_T}\bigr),
\qquad
s_\phi(T)=\bigl|\operatorname{vsupp}(g_T)\bigr|.
\end{align}

Fix a task satisfying the common-anchor condition, and write $c_T=\widetilde f_T(a_S)$.
The corresponding preimage of $c_T$ is
\begin{align}
f_T^{-1}(c_T)=\{u\in\mathcal Z:u_{S_T}=a_{S_T}\},
\end{align}
which has size of $2^{d-k}$. By bijectivity of $v$, the learned preimage $g_T^{-1}(c_T)$ also has size of $2^{d-k}$. However, this preimage contains at least $2^{d-|\operatorname{vsupp}(g_T)|}$, as single solution will have $2^{d-|\operatorname{vsupp}(g_T)|}$ other solutions with the same answer.
Therefore $2^{d-k}\ge 2^{d-|\operatorname{vsupp}(g_T)|}$, and hence
\begin{align}
s_\phi(T)=|\operatorname{vsupp}(g_T)|\ge k
\qquad\text{almost surely}.
\end{align}

\ul{($L(\phi^\star) = k$).}
Having an anchor $a_{S_T}$ also makes every coordinate of $S_T$ essential for $f_T$, because flipping a coordinate at $a_{S_T}$ changes the answer from $c_T$. Thus $s_{\phi^\star}(T)=k$ almost surely, so $\mathcal L(\phi^\star)=k$.

\ul{($\phi^\star$ is unique up to trivial transforms).} Suppose that $\mathcal L(\phi)=k$. 

Suppose $\mathcal L(\phi)=k$. Since $s_\phi(T)\ge k$ almost
surely, we have $s_\phi(T)=k$ almost surely.

Fix a $k$-subset $S$ and define
\begin{align}
F_S:=\{z:h(z)_S=a_S\}.
\end{align}
For almost every task with $S_T=S$, the anchor assumption and bijectivity of $h$ give
\begin{align}
F_S=g_T^{-1}\bigl(\widetilde f_T(a_S)\bigr),
\qquad
|F_S|=2^{d-k},
\qquad
|\vsupp g_T|=k.
\end{align}
Since a preimage of $g_T$ is a union of coordinates faces fixing
$J_T$, each of size $2^{d-k}$, it follows that
$F_S=\{z:z_{J_T}=b_T\}$ for some $b_T$.
The coordinates fixed by a coordinate face are uniquely
determined. Thus the common preimage $F_S$ forces
\begin{equation}
\vsupp(g_T)=J_S,\qquad |J_S|=k,
\quad\text{for almost every }T\mid S_T=S,
\label{eq:common_anchor_aligned_support}
\end{equation}
for a set $J_S$ independent of $T$.

If $z_{J_S}=z'_{J_S}$, then
\Cref{eq:common_anchor_aligned_support} gives
\begin{align}
\widetilde f_T\bigl(h(z)_S\bigr)
=
\widetilde f_T\bigl(h(z')_S\bigr)
\qquad\text{for almost every }T\mid S_T=S.
\end{align}
Joint distinguishability implies $h(z)_S=h(z')_S$.
Hence $h_S$ depends only on $z_{J_S}$, and therefore
\begin{equation}
\bigcup_{i\in S}\vsupp(h_i)\subseteq J_S,
\qquad
\left|\bigcup_{i\in S}\vsupp(h_i)\right|\le k
\quad\text{for every }|S|=k.
\label{eq:common_anchor_union_upper}
\end{equation}
On the other hand, for every $I\subseteq[d]$, the map $h_I$
depends only on the coordinates in $\bigcup_{i\in I} \vsupp h_i$.
Surjectivity of $h$ implies that $h_I$ attains all $2^{|I|}$
binary patterns, and therefore
\begin{equation}
\left|\bigcup_{i\in I} \vsupp h_i\right|\ge |I|.
\label{eq:common_anchor_hall}
\end{equation}
By Hall's marriage theorem~\citep{hall1987representatives}, \Cref{eq:common_anchor_hall} yields a permutation $\sigma$ of $[d]$ such that $\sigma(i)\in \vsupp h_i$ for every $i$.

Suppose that $\sigma(j)\in \vsupp h_i$ for some $j \ne i$.
Since $k<d$, there exists a $k$-subset $S$ containing $i$ but not $j$. Then
\begin{align}
\bigcup_{\ell\in S} \vsupp h_{\ell}
\supseteq
\{\sigma(\ell): \ell\in S\}\cup\{\sigma(j)\},
\end{align}
whose right-hand side has $k+1$ elements, contradicting \Cref{eq:common_anchor_union_upper}.
Thus, $\vsupp h_i=\{\sigma(i)\}$, so 
\begin{align}
h_i(z)=v_i(z_{\sigma(i)})
\end{align}
with $v_i$ being an invertible function, leading the form of $\phi$ stated in the theorem.
Conversely, coordinate permutations and invertible element-wise transforms preserve the cardinality of variable supports, so every representation with those trivial transforms attains $\mathcal L(\phi)=k$.

\rebuttal{\textbf{Discussion on slack dimensions.} Theorem 3 characterizes identifiability through the number of latent coordinates needed to represent each task, rather than through the number of nonzero coefficients in a linear predictor, extending the sparse linear-predictor results to nonlinear task heads. Regarding slack dimensions, a restricted extension follows directly when the additional coordinates are constant. Specifically, consider a representation $z=(u,c)$, where $u \in [0,1]^d$ is sufficient for the task family and c contains arbitrary constant coordinates. Since constant coordinates provide no additional information, minimizing task support reduces to the original problem over u. Empirically, DTS’s MI objectives address the redundancy problem and drive the slack dimensions to constant. However, theory does not show that a pairwise MI objective satisfies the fixed-dimensional theorem’s assumptions.
}
\end{proof}

\clearpage
\section{Additional Experiments}
\ul{\textbf{Q: Is having multiple rollouts important to DTS for downstream learning?}}

\begin{wraptable}{r}{0.6\textwidth}
\vspace{-1.0em}
\captionsetup{labelfont=footnotesize}
\caption{
\footnotesize
\textbf{\methodname requires multiple rollouts.}
}
\label{table:initialization}

\vspace{-0.5em}
\centering
\scalebox{0.72}
{

\begin{tabular*}{0.8\textwidth}{@{\extracolsep{\fill}}p{1.8cm}
R{0.75cm}@{\hspace{0.05cm}}L{0.55cm}
R{0.75cm}@{\hspace{0.05cm}}L{0.55cm}
R{0.75cm}@{\hspace{0.05cm}}L{0.55cm}
R{0.75cm}@{\hspace{0.05cm}}L{0.55cm}
R{0.75cm}@{\hspace{0.05cm}}L{0.55cm}
}
\toprule
\multicolumn{1}{l}{\texttt{Algorithm}}
& \multicolumn{2}{c}{\texttt{K=1}}
& \multicolumn{2}{c}{\texttt{K=4}}
& \multicolumn{2}{c}{\texttt{K=16}}
& \multicolumn{2}{c}{\texttt{K=32}}
& \multicolumn{2}{c}{\texttt{K=128}} \\
\midrule
\texttt{\color{myblue}\methodname}
& \texttt{87.0} & {\tiny $\pm$\texttt{3.3}}
& \texttt{89.7} & {\tiny $\pm$\texttt{2.6}}
& \texttt{91.9} & {\tiny $\pm$\texttt{2.4}}
& \texttt{92.4} & {\tiny $\pm$\texttt{2.5}}
& \texttt{\color{myblue}92.5} & {\tiny $\pm$\texttt{2.6}} \\
\bottomrule
\end{tabular*}
}
\end{wraptable}

\textbf{A:}
\rebuttal{For this experiment, we randomly sampled $K=1,4,16,32$ pairs from 8 lambda values and the 16 seeds of the rollout that was initially used (in total 128). We then applied the same selection rule used in the paper. DTS’s mean downstream performance improves as the candidate budget increases and saturates by $K=32$.} 

\ul{\textbf{Q: Is binarized latents driving the disentanglement?}}

\begin{wraptable}{r}{0.6\textwidth}
\vspace{-1.0em}
\captionsetup{labelfont=footnotesize}
\caption{
\footnotesize
\textbf{\methodname does more than just binarization.}
}
\label{table:binary}

\vspace{-0.5em}
\centering
\scalebox{0.72}
{

\begin{tabular*}{0.72\textwidth}{p{3.6cm} R{0.5cm}@{\hspace{0.05cm}}L{0.5cm}
R{0.5cm}@{\hspace{0.05cm}}L{0.5cm}
R{0.5cm}@{\hspace{0.05cm}}L{0.5cm}
R{0.8cm}@{\hspace{0.05cm}}L{0.8cm}
}
\toprule
\multicolumn{1}{l}{\tt{Algorithm}} & \multicolumn{2}{c}{\makebox[1.05cm]{\tt{Train}}} & \multicolumn{2}{c}{\makebox[1.05cm]{\tt{Val}}} & \multicolumn{2}{c}{\makebox[1.05cm]{\tt{Test}}} & \multicolumn{2}{c}{\makebox[1.05cm]{\tt{$|S|$}}} \\
\midrule
\tt{w/o MI + continuous} & \tt{100} & {\tiny $\pm$\tt{0}} & \tt{98} & {\tiny $\pm$\tt{1}} & \tt{91} & {\tiny $\pm$\tt{6}} & \tt{6} & {\tiny $\pm$\tt{3}} \\
\tt{w/o MI} & \tt{100} & {\tiny $\pm$\tt{0}} & \tt{97} & {\tiny $\pm$\tt{1}} & \tt{91} & {\tiny $\pm$\tt{3}} & \tt{44} & {\tiny $\pm$\tt{24}} \\
\tt{w/o sparsity} & \tt{100} & {\tiny $\pm$\tt{0}} & \tt{98} & {\tiny $\pm$\tt{0}} & \tt{88} & {\tiny $\pm$\tt{1}} & \tt{944} & {\tiny $\pm$\tt{226}} \\
\tt{w/o MI \& sparsity} & \tt{100} & {\tiny $\pm$\tt{0}} & \tt{96} & {\tiny $\pm$\tt{3}} & \tt{83} & {\tiny $\pm$\tt{6}} & \tt{2028} & {\tiny $\pm$\tt{559}} \\
\midrule
\tt{\color{myblue}{\methodname}} & \tt{100} & {\tiny $\pm$\tt{0}} & \tt{97} & {\tiny $\pm$\tt{0}} & \tt{\color{myblue}{93}} & {\tiny $\pm$\tt{2}} & \tt{\color{myblue}{7}} & {\tiny $\pm$\tt{1}} \\
\bottomrule
\end{tabular*}
}
\end{wraptable}

\textbf{A:}
\rebuttal{\citet{hsu2023disentanglement} shows that discretizing the latents can promote disentanglement on its own, without any task supervision. To ablate this effect, we add the variant that uses continuous latents with the proposed masking (denoted as ``w/o MI + continuous''). 
The results show that in our architecture, ``w/o MI + continuous'' and ``w/o MI'' does not have a big difference in test-time accuracy (and even have much sparse solutions), meaning that the gain does not solely come from binarization.} 

\ul{\textbf{Q: How about other sparse baselines?}}

\begin{wraptable}{r}{0.3\textwidth}
\vspace{-1.5em}
\captionsetup{labelfont=footnotesize}
\caption{
\footnotesize
\textbf{\methodname outperforms other sparse baselines.}
}
\label{table:other_sparse}

\vspace{-0.5em}
\centering
\scalebox{0.72}
{

\begin{tabular*}{0.4\textwidth}{p{3.6cm} R{0.5cm}@{\hspace{0.05cm}}L{0.5cm}
}
\toprule
\multicolumn{1}{l}{\tt{Algorithm}} & \multicolumn{2}{c}{\makebox[1.05cm]{\tt{Test}}} \\
\midrule
\tt{Slot Attention} & \tt{47} & {\tiny $\pm$\tt{20}} \\
\tt{Top-k gate} & \tt{71} & {\tiny $\pm$\tt{3}} \\
\midrule
\tt{\color{myblue}{\methodname}} & \tt{92} & {\tiny $\pm$\tt{3}} \\
\bottomrule
\end{tabular*}
}
\vspace{-1em}
\end{wraptable}

\textbf{A:}
\rebuttal{We additionally evaluate with top-k gating ~\citep{fedus2022switch} (nonlinear sparse gating), Slot attention~\citep{locatello2020object} (object-centric models). DTS achieves higher mean test accuracy than both additional baselines. These results show that our proposed making mechanism is important, and just using a nonlinear task head is not enough. 
} 

\ul{\textbf{Q: What is the matching accuracy of ablations, and with binary latents but without masking?}}

\begin{wraptable}{r}{0.35\textwidth}
\vspace{-1.0em}
\captionsetup{labelfont=footnotesize}
\caption{
\footnotesize
\textbf{Matching accuracy.}
}
\label{table:initialization}

\vspace{-0.5em}
\centering
\scalebox{0.72}
{

\begin{tabular*}{0.45\textwidth}{p{3.6cm} R{0.5cm}@{\hspace{0.05cm}}L{0.5cm}
}
\toprule
\multicolumn{1}{l}{\tt{Algorithm}} & \multicolumn{2}{c}{\makebox[1.05cm]{\tt{Matching Acc.}}} \\
\midrule
\tt{w/o MI} & \tt{95} & {\tiny $\pm$\tt{1}} \\
\tt{w/o sparsity} & \tt{98} & {\tiny $\pm$\tt{1}} \\
\tt{w/o MI \& sparsity} & \tt{95} & {\tiny $\pm$\tt{2}} \\
\tt{w/o masking} & \tt{85} & {\tiny $\pm$\tt{3}} \\
\midrule
\tt{\color{myblue}{\methodname}} & \tt{98} & {\tiny $\pm$\tt{1}} \\
\bottomrule
\end{tabular*}
}
\vspace{-0.5em}
\end{wraptable}

\textbf{A:}
\rebuttal{We show the matching accuracy of the three ablations and DTS with binary latents but without task-conditioned masking. The result shows that masking is crucial for disentanglement (as removing masking has a 13\% drop on matching accuracy compared to DTS). Also, the matching accuracy result shows that both sparsity and MI loss is encouraging for disentanglement.
} 

\ul{\textbf{Q: Can you try more seeds?}}

\begin{wraptable}{r}{0.3\textwidth}
\vspace{-1.5em}
\captionsetup{labelfont=footnotesize}
\caption{
\footnotesize
\textbf{Result with 8 seeds.}
}
\label{table:initialization}

\vspace{-0.5em}
\centering
\scalebox{0.72}
{

\begin{tabular*}{0.4\textwidth}{p{3.6cm} R{0.5cm}@{\hspace{0.05cm}}L{0.5cm}
}
\toprule
\multicolumn{1}{l}{\tt{Algorithm}} & \multicolumn{2}{c}{\makebox[1.05cm]{\tt{Test}}} \\
\midrule
\tt{Vanilla} & \tt{88} & {\tiny $\pm$\tt{2}} \\
\tt{Vanilla w/o search} & \tt{89} & {\tiny $\pm$\tt{2}} \\
\midrule
\tt{\color{myblue}{\methodname}} & \tt{91} & {\tiny $\pm$\tt{3}} \\
\bottomrule
\end{tabular*}
}
\end{wraptable}

\textbf{A:}
\rebuttal{We evaluated \methodname and the vanilla baseline using 4 additional random seeds (8 seeds in total). The results show that \methodname continues to outperform the vanilla baseline, both with and without the sparsity-aware downstream learning, with a statistically significant difference (paired $t$-test, $p = 0.01$).
}

\end{document}